\documentclass[10pt]{article}
\usepackage[preprint]{tmlr}

\usepackage{amsmath,amsfonts,bm}

\def\eqref#1{equation~\ref{#1}}

\def\1{\bm{1}}

\DeclareMathAlphabet{\mathsfit}{\encodingdefault}{\sfdefault}{m}{sl}
\SetMathAlphabet{\mathsfit}{bold}{\encodingdefault}{\sfdefault}{bx}{n}

\usepackage{float}
\newfloat{algorithm}{tbp}{loa}
\floatname{algorithm}{Algorithm}
\usepackage[hidelinks]{hyperref}
\usepackage{url}
\usepackage{booktabs}
\usepackage{graphicx}
\usepackage{amsmath,amssymb,amsthm}

\newcommand{\embed}{\mathrm{embed}}
\newcommand{\backbonea}{NV-Tesseract}
\newtheorem{proposition}{Proposition}

\title{An Audit Framework for Forecast Influence, Latent Localization, and Channel Coupling in Multivariate Forecasting}

\author{
  \name Muyan Anna Li \email annali@nvidia.com \\
  \addr NVIDIA
  \AND
  \name Mani Ravikiran \email mravikiran@nvidia.com\\
  \addr NVIDIA
  \AND
  \name Aditi Gautam  \email adgautam@nvidia.com\\
  \addr NVIDIA
}

\def\month{MM}
\def\year{YYYY}
\def\openreview{\url{https://openreview.net/forum?id=XXXX}}

\begin{document}
\maketitle

\begin{abstract}
Auditing a multivariate forecaster requires answering more than one version
of \textit{which channel matters?} A channel may affect a selected forecast,
localize change in the model's latent representation, or interact
non-additively with another channel in that representation. We introduce a post-hoc framework that separates these three questions. For
target-specific forecast influence, it keeps the target channel observed and
uses forecast Jacobian or forecast Shapley to rank auxiliary channels at
every forecast horizon. For latent localization, it computes channel-level
embedding-transition scores and aggregates them into a scale-conditioned
cumulative-depth--channel tensor. For latent coupling, it applies
vector-valued Harsanyi second differences to latent displacement vectors.
Each output is evaluated with a matched test: forecast deletion and donor
replacement for forecast rankings, leave-one-channel-out latent intervention
for localization, and cross-channel-pathway bypass for coupling.

Across four forecasting interfaces on matched datasets, forecast
Shapley rankings outperform random rankings on every interface, but do not
consistently beat the strongest baseline. Forecast Jacobian has higher
average deletion scores than Integrated Gradients on every interface while
requiring substantially less computation. Under donor replacement, both
proposed forecast rankings remain better than random but change in magnitude,
indicating that forecast-influence conclusions depend on the intervention.
For latent localization, Jacobian-flow scores agree with direct
leave-one-channel-out effects (\(\rho=0.776\); \(1.85\times\) top-decile
enrichment), but a normalized residual of \(1.859\)---which exceeds the
transition magnitude itself---shows that the scores do not accurately
reconstruct the full latent transition. For latent coupling, the coupling
statistic drops approximately four orders of magnitude when an exposed
cross-channel mixing pathway is bypassed. The framework therefore supplies
distinct, empirically bounded diagnostics for forecast influence, latent
localization, and latent coupling rather than a single universally valid
importance score.
\end{abstract}

\section{Introduction}
\label{sec:intro}

Modern multivariate forecasters are used to make predictions from collections of related series, such as weather variables, electricity loads, financial indicators, or health signals. When such a model changes a prediction for one target series, an analyst may want to make several different decisions. They may want to identify auxiliary channels that changed that forecast; inspect which channels account for a change in the model's internal representation; or determine whether the model combines a pair of channels non-additively. These are all reasonable forms of model audit, but they are not the same question.

The distinction is consequential. The first question concerns the effect of an auxiliary channel on a selected output and can support an audit of that particular prediction. The second concerns where movement occurs in the encoder's representation and can reveal how the model processes a changing context. The third concerns cross-channel computation in that representation. A channel can strongly affect a hidden representation but have little effect on a particular forecast because the readout suppresses that direction. Likewise, two channels can be non-additively coupled in the representation even when neither is highly ranked for the forecast. Thus, a single answer to ``which channel matters?'' can be misleading unless its target is made explicit.

Existing methods provide useful answers to individual parts of this problem. Gradient, Integrated Gradients, Shapley, and occlusion methods attribute a chosen forecast output to input features under a specified baseline or intervention~\citep{lime,shap,shapleyvalue,ig,deeplift}. Time-series methods such as TimeSHAP, ShapTime, temporal surrogates, and WinIT adapt this output-attribution idea to event grouping, temporal structure, or windowed occlusion~\citep{timeshap,shaptime,tsmule,winit}. These methods can therefore rank channels for a selected forecast. However, their scores do not by themselves characterize movement in a latent representation or non-additive latent coupling.

Conversely, forecasting architectures often expose attention, feature-mixing mechanisms, or reusable latent representations~\citep{tft,informer,patchtst,moment,crossformer,itransformer,tsmixer}. Such quantities can help inspect internal dynamics, and temporal semantic flow measures scalar latent movement across consecutive contexts~\citep{nvexplainv1}. Yet a large latent change is not automatically evidence of influence on a selected forecast. Harsanyi differences provide a principled language for non-additivity~\citep{harsanyi}, but the resulting interaction still depends on the chosen value function and does not itself imply forecast importance or data-generating causality. These strands therefore leave open a practical auditing problem: how to distinguish forecast influence, latent localization, and latent coupling while evaluating each object against evidence appropriate to its meaning.

We introduce a post-hoc framework that makes this separation operational. For target-specific forecast influence, the framework keeps the target channel observed and ranks the remaining channels separately for every forecast horizon. For latent localization, it assigns channel-level scores to changes in the embedding between consecutive historical contexts and aggregates them into a scale-conditioned cumulative-depth--channel tensor. For latent coupling, it computes vector-valued Harsanyi second differences of latent displacement vectors. The three paths share a frozen forecaster and a channel-player formulation, but neither latent quantity is treated as a surrogate for target-forecast attribution.

\begin{figure}[t]
\centering
\includegraphics[width=\linewidth]{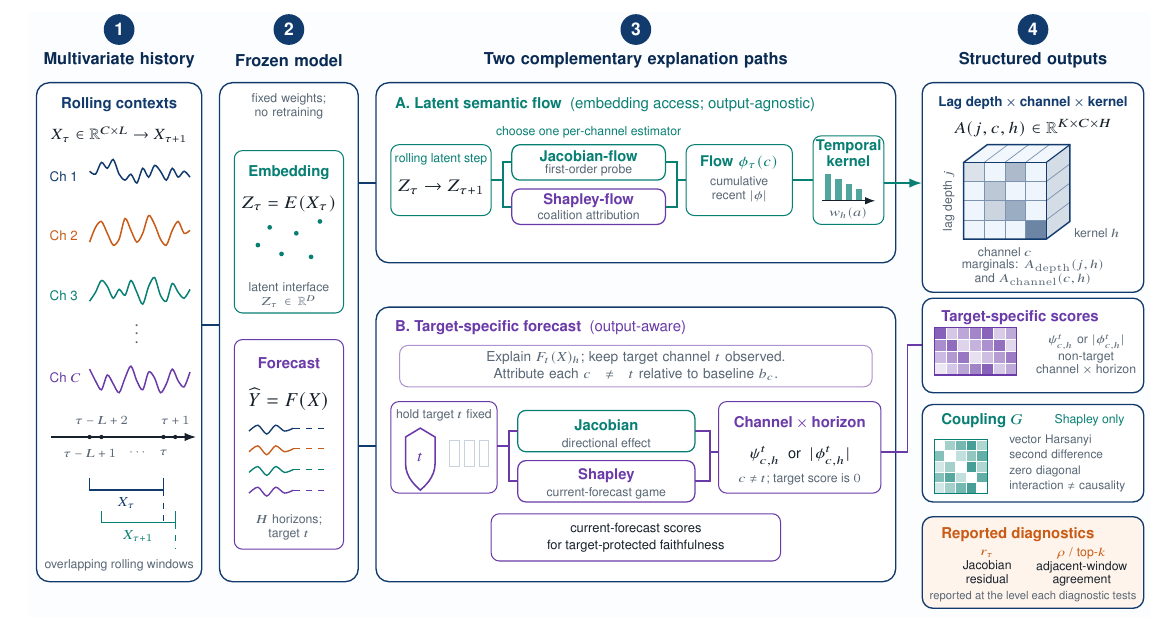}
\caption{The proposed audit framework separates three audit questions. The output-aware path ranks non-target channels for each horizon of a protected target forecast. The latent path localizes embedding-transition movement in a scale-conditioned cumulative-depth--channel tensor and diagnoses pairwise non-additivity with a vector-Harsanyi coupling matrix. Here $q\in{1,\ldots,Q}$ indexes temporal scale and is distinct from forecast horizon $h\in{1,\ldots,H}$.}
\label{fig:framework_workflow}
\end{figure}

Figure~\ref{fig:framework_workflow} summarizes the framework. The output-aware path asks which non-target channels affect a protected target forecast. The embedding-access path instead asks which channels localize movement in the latent representation and which pairs exhibit non-additive behavior in that movement. Its lag-depth axis is cumulative: it summarizes the accumulation of recent transition scores over nested history depths and temporal scales, rather than assigning an isolated causal effect to a single lag.

A central design choice is to match every explanation object to its own evaluation. We assess target-specific forecast rankings using protected-target deletion, donor replacement, runtime, and adjacent-window stability. We assess latent localization by comparing transition--channel scores with matched leave-one-channel-out latent interventions. We assess coupling by bypassing an exposed cross-channel pathway while holding the remaining checkpoint fixed. These tests are deliberately not interchangeable: deletion does not validate a latent tensor, latent intervention does not establish forecast influence, and pathway response does not establish causal interactions in the data.

Technically, the latent component extends the scalar temporal semantic-flow formulation of \citet{nvexplainv1} from a temporal axis to a feature axis. Jacobian-flow provides an \(O(C)\) first-order channel-localization score and an explicit residual that reveals whether the channel-wise probes reconstruct the complete latent transition. Shapley-flow provides a coalition-based alternative, with exact axiomatic behavior in small games and a constrained sampled approximation in larger games. We aggregate the channel-resolved scores into a scale-conditioned cumulative-depth--channel tensor and derive a coupling matrix that vanishes for channel-additive encoders. Overall, our contributions are as follows:

\begin{itemize}
\item We formalize target-specific forecast influence, latent channel localization, and latent channel coupling as separate audit questions with distinct value functions, explanation objects, and validation targets.

\item We construct a scale-conditioned cumulative-depth--channel tensor from Jacobian- or Shapley-flow and a vector-Harsanyi coupling matrix that vanishes for channel-additive encoders. We establish univariate Shapley reduction, Shapley efficiency, and a Jacobian residual bound.

\item We evaluate output-aware rankings across four frozen forecasting interfaces, including a 321-channel stress test, runtime measurements, donor replacement, and adjacent-window stability. Forecast Shapley is better than random but not uniformly strongest, while forecast Jacobian has higher macro point estimates than Integrated Gradients at lower cost.

\item We separately evaluate the latent claims. A matched intervention supports Jacobian cell ordering but not additive reconstruction; tensor sensitivity distinguishes robust channel marginals from configuration-dependent cumulative-depth profiles; and a paired pathway bypass shows that coupling responds to exposed cross-channel mixing.

\end{itemize}

\section{Related Work}
\label{sec:related}

\paragraph{Output-space attribution and feature removal.}
General attribution methods explain a chosen model behavior through local surrogates, cooperative games, gradients, activation differences, or feature removal~\citep{lime,shap,shapleyvalue,ig,deeplift}. In particular, removal-based methods differ in three consequential choices: how an input is removed or replaced, which model behavior is measured, and how the resulting effects are summarized~\citep{covert2021removal}. These choices determine the meaning of an explanation. For example, a Shapley value, an Integrated Gradients score, and an occlusion score need not answer the same question even when they are computed for the same model and input. This perspective motivates our target-protected forecast game and our explicit donor-intervention check. We do not treat local-mean deletion as a universal definition of importance; rather, it defines one output-space intervention under which a ranking is evaluated.

\paragraph{Time-series forecast attribution.}
Time-series explainers adapt output attribution to temporal dependence and the joint time--feature structure of an input. FIT measures an observation's contribution to a change in the predictive distribution while accounting for temporal distribution shift~\citep{fit}. The TSR benchmark shows that saliency can fail when time and feature dimensions are conflated, and proposes a two-stage temporal rescaling procedure~\citep{tsr}. Dynamask learns instance-specific dynamic masks over time--feature cells~\citep{dynamask}; TimeSHAP groups events and features in recurrent sequences, ShapTime provides plug-in forecasting explanations, and temporal surrogates preserve segment structure~\citep{timeshap,shaptime,tsmule}. WinIT measures feature-removal effects over windows in order to account explicitly for dependence among successive observations of a feature~\citep{winit}. These approaches are closely related to our output-aware path: each defines an input-space or forecast-output notion of relevance under a particular perturbation or value function. The framework differs not by claiming that prior work ignores temporal structure, but by separating this forecast-influence question from two distinct latent questions. A strong output attribution does not by itself validate a statement about latent transition movement or latent coupling.

\paragraph{Intrinsic and representation-level interpretation.}
Another line of work builds interpretability into a forecasting architecture. Temporal Fusion Transformers use variable-selection networks and interpretable attention to expose feature and temporal signals~\citep{tft}, while interpretable multi-variable LSTMs construct variable-specific hidden representations and attention weights~\citep{imvlstm}. Such signals can be valuable architecture-specific diagnostics, but attention or selection weights are not automatically faithful attributions to a selected forecast~\citep{attention,attentionrollout,adebayo2018sanity}. Representation-level explanation has also been studied through surrogate models. TIMEX learns a time-series surrogate with model-behavior consistency, including consistency between relations in the surrogate's explanation space and those in the pretrained model's latent space~\citep{timex}. In contrast, our latent path directly probes transitions in the frozen forecaster's own embedding interface. It localizes channel-associated movement in that representation, rather than learning a separate explanation representation or interpreting an architecture-specific attention mechanism.

\paragraph{Temporal semantic flow and feature-axis localization.}
\citet{nvexplainv1} introduced scalar temporal semantic flow, lag--horizon temporal attribution, and structure-preserving local surrogates. This work characterizes how latent movement accumulates along the temporal axis. The present work addresses the complementary feature axis: it resolves a latent transition into channel-local Jacobian- or Shapley-flow scores and aggregates them into a scale-conditioned cumulative-depth--channel tensor. The resulting depth axis is cumulative rather than an isolated-lag attribution. Crucially, the latent tensor remains output-agnostic: it is not presented as a surrogate for target-specific forecast influence, and we evaluate it through matched latent intervention rather than forecast deletion.

\paragraph{Interaction attribution and latent coupling.}
Feature-interaction methods extend scalar-output attribution beyond main effects. The Shapley--Taylor interaction index distributes a scalar prediction among interactions of different orders~\citep{shapleytaylor}, and Archipelago combines interaction detection with feature-set attribution for black-box prediction models~\citep{archipelago}. These methods define non-additivity for a scalar output value function. Our coupling object instead operates on \emph{latent displacement vectors}: it takes a Harsanyi second difference before applying a norm. This order avoids apparent interaction caused solely by the geometry of a scalar norm applied to non-collinear but additive channel effects. The resulting coupling matrix measures model- and baseline-conditional non-additivity in latent movement; it is neither a Shapley interaction index nor evidence of data-generating causality.

\paragraph{Positioning.}
The framework is therefore not proposed as a universal replacement for existing forecast explainers, intrinsic forecasting models, or interaction-attribution methods. Its contribution is an audit framework that distinguishes three explanation objects--target-specific forecast influence, latent channel localization, and latent channel coupling--and connects each object to an evaluation that tests the interpretation it is intended to support.

\section{Audit Framework}
\label{sec:framework}

\subsection{Setup and Question Formulation}

We audit a frozen multivariate forecaster through three deliberately different questions. Let

$$
X\in\mathbb{R}^{C\times L}
$$

denote a context window with \(C\) channels and \(L\) historical observations per channel, and let

$$
F:\mathbb{R}^{C\times L}\rightarrow\mathbb{R}^{C\times H}
$$

denote the forecasting interface, where \(H\) is the forecast horizon. We write \(F_r(X)_h\) for the forecast at horizon \(h\in[H]\) for target channel \(r\in[C]\), where \([C]=\{1,\ldots,C\}\). We reserve \(t\) and \(\tau\) for time indices throughout.

The first question concerns a selected forecast \(F_r(X)_h\) and requires only forecast access. The second and third questions concern the forecaster's internal representation and require an embedding interface

$$
\embed:\mathbb{R}^{C\times L}\rightarrow\mathbb{R}^{D}.
$$

These two are therefore output-agnostic: neither is indexed by a target channel \(r\) or forecast horizon \(h\). The three questions, their explanation objects, and their matched evaluations are:

\begin{description}
\item[Forecast influence (Section~\ref{sec:output_aware}).]
Which auxiliary channels affect \(F_r(X)_h\)? The explanation object is a channel--horizon ranking computed under target-protected replacement. It is evaluated by target-protected deletion; donor replacement, runtime, and adjacent-window stability delimit transfer and practical scope.

\item[Latent localization (Section~\ref{sec:latent_localization}).]
Which channels account for movement in the model's embedding between consecutive contexts? The explanation object is a set of per-channel transition scores, aggregated into a scale-conditioned cumulative-depth--channel tensor. Jacobian-flow cells are evaluated by a matched leave-one-channel-out latent intervention; the Shapley-flow tensor shares the same assembly pipeline but has no separate matched evaluation in this work. Reconstruction residual and tensor sensitivity delimit interpretation.

\item[Latent coupling (Section~\ref{sec:channel_coupling}).]
Which channel pairs interact non-additively in the latent transition? The explanation object is a channel-coupling matrix computed from vector-valued Harsanyi second differences. It is evaluated by a paired cross-channel-pathway bypass; conclusions remain baseline-, interface-, and model-conditional.
\end{description}


\subsection{Target-Specific Forecast Influence}
\label{sec:output_aware}

Which \emph{auxiliary} channels affect \(F_r(X)_h\)? To ensure that the answer concerns information supplied by other channels rather than the removal of the target's own history, we always keep channel \(r\) observed and replace only the remaining channels.

Let

$$
\mathcal{C}_{-r}=[C]\setminus\{r\}
$$

be the set of non-target channels, and let \(b_c\in\mathbb{R}^{L}\) be the replacement trajectory for channel \(c\). The headline experiments use that channel's local mean. For any subset \(S\subseteq\mathcal{C}_{-r}\), define the protected replacement input \(X^{(S;r)}\) row-wise by

$$
\left(X^{(S;r)}\right)_c
=
\begin{cases}
X_c, & c=r \ \text{or}\ c\in S,\\
b_c, & c\in\mathcal{C}_{-r}\setminus S.
\end{cases}
$$

Thus, \(X^{(\emptyset;r)}\) retains only the target channel, whereas \(X^{(\mathcal{C}_{-r};r)}=X\). This replacement rule defines the meaning of forecast influence throughout this section: it is conditional on the chosen baseline and does not claim a baseline-free or causal notion of importance.

\subsubsection{Forecast Jacobian}

For a differentiable forecasting interface, the first estimator is a directional first-order approximation to replacing a whole auxiliary-channel trajectory:

$$
\psi^{r,\mathrm{jac}}_{c,h}
=
\left|
\left\langle
\nabla_{X_c}F_r(X)_h,\,
X_c-b_c
\right\rangle
\right|,
\qquad
c\in\mathcal{C}_{-r},\ h\in[H].
$$

The signed inner product approximates the change induced by replacing only channel \(c\),

$$
F_r(X)_h-
F_r\!\left(X^{(\mathcal{C}_{-r}\setminus\{c\};r)}\right)_h,
$$

and we take its magnitude only after summing across lags. The score is therefore a directional Taylor effect for channel replacement, not an elementwise \(\ell_1\) saliency score. If a full \(C\)-channel display is needed, we set the protected target score to zero.

For forecasters with per-window normalization, derivatives are evaluated in the model's local normalized input chart so that the derivative and replacement direction use consistent coordinates. Models without per-window normalization use the ordinary input derivative. This estimator is local: it does not evaluate a fully replaced input and should not be interpreted as an exact finite-deletion effect. Appendix~\ref{app:forecast_jacobian_details} gives the implementation details and black-box fallback.

\subsubsection{Forecast Shapley}

Forecast Shapley provides a coalition-based alternative under the same protected replacement semantics. For each horizon \(h\), define the scalar forecast game

$$
v_h^r(S)
=
F_r\!\left(X^{(S;r)}\right)_h,
\qquad
S\subseteq\mathcal{C}_{-r}.
$$

The signed Shapley contribution of auxiliary channel \(c\) is

$$
\psi^{r,\mathrm{shap}}_{c,h}
=
\sum_{S\subseteq\mathcal{C}_{-r}\setminus\{c\}}
\frac{|S|!\left(|\mathcal{C}_{-r}|-|S|-1\right)!}
{|\mathcal{C}_{-r}|!}
\left[
v_h^r(S\cup\{c\})-v_h^r(S)
\right].
$$

We rank channels by \(\left|\psi^{r,\mathrm{shap}}_{c,h}\right|\). Exact computation is used when there are at most eight non-target players; larger games use the constrained sampled estimator in Appendix~\ref{app:shapley_computation}. At every horizon, exact Shapley values satisfy, and the constrained estimator enforces,

$$
\sum_{c\in\mathcal{C}_{-r}}
\psi^{r,\mathrm{shap}}_{c,h}
=
F_r(X)_h-
F_r\!\left(X^{(\emptyset;r)}\right)_h.
$$

This efficiency relation holds for the protected forecast game; the latent coalition game in Section~\ref{sec:latent_localization} satisfies an analogous but distinct relation.

Both estimators answer the same bounded question: under the specified replacement rule, which non-target channels most affect \(F_r(X)_h\) while the target history remains observed? Section~\ref{sec:eval_faithfulness} evaluates them by target-protected deletion under the same local-mean semantics. The donor experiment holds rankings fixed and changes the intervention, testing transferable ordering rather than intervention invariance. Runtime and adjacent-window stability describe practical cost and sensitivity. None of these tests establishes latent localization, latent coupling, or causal influence in the data-generating process.

\subsection{Latent Channel Localization}
\label{sec:latent_localization}

Which channels account for movement in the model's embedding as a rolling context advances? Let

$$
X_\tau\in\mathbb{R}^{C\times L},
\qquad
Z_\tau=\embed(X_\tau)\in\mathbb{R}^{D},
$$

denote the context and embedding at transition \(\tau\). Temporal semantic flow~\citep{nvexplainv1} measures the scalar latent displacement \(m_\tau=\|Z_{\tau+1}-Z_\tau\|_2\). Rather than treating \(m_\tau\) as a forecast attribution, we decompose it into channel-level scores that reveal where latent movement is concentrated. This analysis is output-agnostic: it contains no selected target \(r\) or horizon \(h\).

\subsubsection{Jacobian-Flow Localization}

Let \(\Delta X_\tau=X_{\tau+1}-X_\tau\) be the rolling-window update. Its channel-\(c\) component \(\Delta X_\tau^{(c)}\) retains the update in row \(c\) and is zero elsewhere:

$$
\left(\Delta X_\tau^{(c)}\right)_{c'}
=
\begin{cases}
\left(\Delta X_\tau\right)_c, & c'=c,\\
0, & c'\ne c.
\end{cases}
$$

For a secant scale \(s_{\mathrm J}>0\), we probe the encoder's local response in the direction of channel \(c\)'s update with a symmetric finite difference,

$$
\widehat{\Delta Z}^{(c)}_\tau
=
\frac{
\embed\!\left(X_\tau+s_{\mathrm J}\Delta X_\tau^{(c)}\right)
-
\embed\!\left(X_\tau-s_{\mathrm J}\Delta X_\tau^{(c)}\right)
}{
2s_{\mathrm J}
},
$$

and define the Jacobian-flow localization score

$$
\phi^{\mathrm{jac}}_\tau(c)
=
\left\|
\widehat{\Delta Z}^{(c)}_\tau
\right\|_2.
$$

This requires \(O(C)\) embedding evaluations per transition after batching. Because the probes are local and the encoder is generally nonlinear, their channel-wise sum need not reconstruct the full latent step. We therefore report the reconstruction residual

$$
r^{\mathrm{rec}}_\tau
=
\frac{
\left\|
(Z_{\tau+1}-Z_\tau)
-
\sum_{c=1}^{C}\widehat{\Delta Z}^{(c)}_\tau
\right\|_2
}{
\|Z_{\tau+1}-Z_\tau\|_2+\epsilon
},
$$

where \(\epsilon>0\) prevents division by zero. A small residual confirms accurate first-order additive reconstruction of the latent transition vector (Appendix~\ref{app:jacobian_residual_bound} gives the smoothness bound). A large residual does not invalidate the channel ranking, but it rules out interpreting the scores as an accurate additive decomposition of the full transition.

\subsubsection{Coalition-Based Shapley-Flow}

Shapley-flow provides a coalition-based alternative with exact axiomatic properties in small games. Let \(\bar X_{\tau,c}\in\mathbb{R}^{L}\) be a per-channel baseline at time \(\tau\), which may be time-invariant (zero or global mean) or window-dependent (local mean or last value). For a coalition \(S\subseteq[C]\), define

$$
\left(X_\tau^{(S)}\right)_c
=
\begin{cases}
(X_\tau)_c, & c\in S,\\
\bar X_{\tau,c}, & c\notin S,
\end{cases}
$$

using the same baseline and masking at both transition endpoints. The latent displacement vector and its norm are

$$
d_\tau(S)
=
\embed\!\left(X_{\tau+1}^{(S)}\right)
-
\embed\!\left(X_\tau^{(S)}\right),
\qquad
v_\tau(S)=\|d_\tau(S)\|_2.
$$

The Shapley-flow contribution of channel \(c\) is

$$
\phi^{\mathrm{shap}}_\tau(c)
=
\sum_{S\subseteq[C]\setminus\{c\}}
\frac{|S|!(C-|S|-1)!}{C!}
\left[
v_\tau(S\cup\{c\})-v_\tau(S)
\right].
$$

Exact enumeration is used for \(C\leq8\); larger games use the constrained sampled approximation in Appendix~\ref{app:shapley_computation}. Exact Shapley-flow satisfies

$$
\sum_{c=1}^{C}\phi^{\mathrm{shap}}_\tau(c)
=
v_\tau([C])-v_\tau(\emptyset).
$$

With a time-invariant baseline, \(v_\tau(\emptyset)=0\) and \(v_\tau([C])=m_\tau\), so contributions sum exactly to the temporal semantic-flow magnitude; when \(C=1\) this reduces to \(m_\tau\) (Proposition~\ref{prop:univariate_reduction}). Since \(\phi^{\mathrm{shap}}_\tau(c)\) can be signed, the nonnegative magnitude fed into the tensor is

$$
a_\tau^{\mathrm{shap}}(c)
=
\left|
\phi^{\mathrm{shap}}_\tau(c)
\right|.
$$

The matched leave-one-channel-out intervention evaluates the ordering of Jacobian-flow cells \(\phi^{\mathrm{jac}}_\tau(c)\), not additive reconstruction and not the Shapley-flow tensor. The finite reference is

$$
u_\tau(c)
=
\left\|
d_\tau([C])
-
d_\tau([C]\setminus\{c\})
\right\|_2.
$$

Section~\ref{sec:eval_tensor_intervention} compares \(\phi^{\mathrm{jac}}_\tau(c)\) with \(u_\tau(c)\) across transition--channel cells to test whether the Jacobian ranking agrees with direct finite effects. Shapley-flow shares the tensor assembly pipeline but has no separate matched latent evaluation in this work.

\subsubsection{Scale-Conditioned Cumulative-Depth--Channel Tensor}

Per-channel transition scores from either estimator are aggregated into a multi-scale display that tracks how latent-localization magnitude accumulates over nested history depths. Let

$$
\mathcal{T}_t=\{t-K,\ldots,t-1\}
$$

be the \(K\) transitions preceding analysis time \(t\), and let \(a_\tau(c)\) denote \(\phi^{\mathrm{jac}}_\tau(c)\) or \(a_\tau^{\mathrm{shap}}(c)\); both are nonnegative by construction. For \(q\in[Q]\), we use the temporal-kernel family from \citet{nvexplainv1},

$$
w_q(p)=\exp\!\left(-\frac{p}{s_q}\right),
\qquad
s_q=s_{\min}+\frac{q-1}{Q-1}(s_{\max}-s_{\min}),
$$

where \(p\geq0\) counts transitions before the most recent one. In the reported implementation \(s_{\min}=4\), \(s_{\max}=K\), and \(s_1=s_{\min}\) when \(Q=1\). The number of temporal scales \(Q\) is independent of the forecast horizon \(H\).

The cumulative unnormalized score at depth \(j\in[K]\) is

$$
R(j,c,q)
=
\sum_{p=0}^{j-1}
a_{t-1-p}(c)\,w_q(p).
$$

Because all terms are nonnegative, \(R\) is monotone in \(j\): including one more transition can only increase the score. The depth axis therefore reflects accumulation across nested histories, not isolated lag effects; the increment \(R(j+1,c,q)-R(j,c,q)=a_{t-1-j}(c)\,w_q(j)\) identifies which transition is newly included when depth grows by one.

A joint softmax over depth--channel pairs, applied separately per scale, normalizes the tensor for display:

$$
A(j,c,q)
=
\frac{
\exp\!\left(R(j,c,q)/T_{\mathrm{sm}}\right)
}{
\sum_{j'=1}^{K}\sum_{c'=1}^{C}
\exp\!\left(R(j',c',q)/T_{\mathrm{sm}}\right)
},
\qquad T_{\mathrm{sm}}>0.
$$

Each slice \(A(:,:,q)\) is a probability distribution over depth--channel pairs, with marginals

$$
A_{\mathrm{depth}}(j,q)=\sum_{c=1}^{C}A(j,c,q),
\qquad
A_{\mathrm{channel}}(c,q)=\sum_{j=1}^{K}A(j,c,q).
$$

Because scores accumulate monotonically, the softmax can concentrate mass at deeper rows, making the depth profile sensitive to \(K\), \(T_{\mathrm{sm}}\), and the scale range. Channel marginals are empirically more stable (Section~\ref{sec:results_tensor_intervention}). We therefore treat \(A_{\mathrm{channel}}\) as the primary summary and report full tensor sensitivity in Appendix~\ref{app:latent_tensor_sensitivity}.

\subsection{Latent Channel Coupling}
\label{sec:channel_coupling}

Which channel pairs interact non-additively in the latent transition? Following the Harsanyi second-difference language discussed in Section~\ref{sec:related}, we measure non-additivity directly on the latent displacement vectors rather than on their scalar norms, which avoids spurious apparent interaction from non-collinear but additive channel effects.

For distinct channels \(c,c'\in[C]\), the transition-level coupling magnitude is the norm of the vector second difference,

$$
G_\tau(c,c')
=
\left\|
d_\tau(\{c,c'\})
-
d_\tau(\{c\})
-
d_\tau(\{c'\})
+
d_\tau(\emptyset)
\right\|_2,
$$

with \(G_\tau(c,c)=0\). Averaging over the \(K\) preceding transitions gives the coupling matrix

$$
G(c,c')
=
\frac{1}{|\mathcal{T}_t|}
\sum_{\tau\in\mathcal{T}_t}
G_\tau(c,c').
$$

In practice the channel set is capped at \(\min(C,18)\) to keep the all-pairs computation tractable and consistent with the model's training width; see Section~\ref{sec:eval_coupling} for details.

The motivation for operating on vectors before taking the norm is direct. If the encoder is channel-additive,

$$
\embed(X)=a+\sum_{c=1}^{C}f_c(X_c),
$$

then \(d_\tau(\{c,c'\})-d_\tau(\{c\})-d_\tau(\{c'\})+d_\tau(\emptyset)=\mathbf{0}\) for every pair under a channelwise coalition baseline, so \(G_\tau(c,c')=0\) exactly (Proposition~\ref{prop:zero_coupling}). A large off-diagonal entry of \(G\) therefore signals genuine non-additive interaction in the latent transition under the chosen baseline, not a norm-geometry artifact. It is not a Shapley interaction index, a statement about a selected forecast, or evidence of causal interaction in the data-generating process. The paired pathway-bypass experiment tests whether \(G\) responds to an exposed cross-channel computation, but does not establish that pathway as the sole source of coupling or generalize to separately trained models. Proofs of univariate Shapley reduction, Shapley efficiency, and zero coupling for channel-additive encoders appear in Propositions~\ref{prop:univariate_reduction}, \ref{prop:shapley_efficiency}, and~\ref{prop:zero_coupling}. Appendix~\ref{app:background_notation_algorithm} gives the temporal-axis background, consolidated notation, and end-to-end pseudocode for the latent path.

\section{Evaluation Design}
\label{sec:evaluation_protocol}

Section~\ref{sec:framework} defined three explanation objects with distinct
semantics: target-specific forecast influence, latent channel localization, and
latent channel coupling. We evaluate each object only with its matched test. This section establishes the shared study scope--datasets,
frozen forecasting interfaces, and the common experimental protocol--and then
specifies the three matched evaluations in the same order as the framework.
Section~\ref{sec:results} reports the resulting evidence in this order; evidence
for one diagnostic is not used to validate another.

\subsection{Shared Study Scope}

\subsubsection{Datasets}
\label{sec:datasets}

Our suite contains five multivariate time-series panels: Weather (21 channels)
from Jena meteorology~\citep{mpijenaweather}, ETTm1 (7 channels) from
transformer operation~\citep{informer}, Exchange (8 channels) from daily
exchange rates~\citep{lai2018lstnet}, ILI (7 channels) from U.S.\ influenza
surveillance~\citep{cdcfluview}, and ECL (321 channels) from electricity
demand~\citep{trindade2015ecl}. Together they span meteorology, energy, finance,
and public health at sampling frequencies from 10 minutes to one week. We use
the harmonized panels provided by
\texttt{datasetsforecast}~\citep{datasetsforecast}.

Unless stated otherwise, we evaluate 30 equally spaced context-window origins
from each dataset's final 20\% chronological test segment, using context length
\(L=512\) and forecast horizon \(H=72\). We explain three prespecified target
channels per panel: the first, rounded-midpoint, and last channel. For each
target \(r\), all remaining \(C-1\) channels are candidates in the
target-specific forecast ranking. Evaluation windows are not selected by
forecast error, and no future target values are used.

\subsubsection{Frozen Forecasting Interfaces}
\label{sec:eval_cross_backbone}

All analyses are post hoc: no forecaster is retrained or fine-tuned. We
evaluate four frozen interfaces across two complementary benchmarks.

\paragraph{NV-Tesseract~\citep{gautam2026crosschannel}.}
A cross-channel multivariate forecaster with an exposed channel-mixing pathway.
We use the publicly released checkpoint \texttt{run8\_best\_model\_cr.pt} from
\texttt{nvidia/nv-tesseract-forecasting}. NV-Tesseract participates in
both the five-dataset primary benchmark and the matched common-four comparison.
Its cross-channel pathway enables the coupling bypass and attention rollout
diagnostics; no other forecaster exposes these.

\paragraph{Chronos-2~\citep{chronos2}.}
A probabilistic time-series foundation model that couples variates through
grouped-variate attention. We use its released grouped-variate forecasting
interface directly, without adapter modifications. Chronos-2 participates in
both benchmarks.

\paragraph{MOMENT~\citep{moment}.}
A large pre-trained time-series transformer (\texttt{AutonLab/MOMENT-1-large})
used via its masked-reconstruction forecasting interface. MOMENT is
channel-independent, so we apply a parameter-free orthonormal DCT-II adapter:
the panel is transformed across the channel axis, each transformed series is
forecast independently, and forecasts are mapped back through the exact inverse
transform. Results for MOMENT are therefore conditional on this fixed adapter
rather than evidence of native cross-channel modeling. MOMENT participates in
both benchmarks.

\paragraph{TimesFM~\citep{timesfm}.}
A channel-independent transformer forecaster
(\texttt{google/timesfm-2.5-200m-transformers}), used with the same
orthonormal DCT-II adapter as MOMENT and its released point-forecast interface.
TimesFM participates in the common-four comparison only: it did not complete
the 321-channel ECL protocol under the fixed budget, so ECL is excluded from
all TimesFM aggregates and no partial ECL scores are reported.

\paragraph{Benchmark structure.}
The \emph{five-dataset primary benchmark} covers NV-Tesseract, Chronos-2, and
MOMENT on all five panels. The \emph{common-four comparison} covers all four
forecasters on ETTm1, Exchange, ILI, and Weather, providing a matched
quality--cost comparison with identical dataset and window coverage. Coupling
bypass and attention rollout are available only for NV-Tesseract. Latent
analyses for all forecasters are conditional on the representation pooling
specified in Appendix~\ref{app:evaluation_details}; multi-baseline Integrated
Gradients verifies embedding-adapter numerical completeness separately, testing
the integration and differentiation path rather than ranking or
latent-localization quality (Appendices~\ref{app:ig_completeness_protocol}
and~\ref{app:ig_results}).

\subsubsection{Common Experimental Protocol}
\label{sec:experimental_setup}

Inputs are standardized independently by window and channel. Headline
forecast-deletion experiments replace deleted auxiliary channels with their
per-window local means and always retain the target channel. All stochastic
methods use fixed seeds, and all reported intervals follow the
matched-window bootstrap procedures in Appendix~\ref{app:evaluation_details}.

For forecast Shapley, we use exact coalition enumeration when the number of
non-target players is eight or fewer (Appendix~\ref{app:shapley_computation});
larger games use a sampled-coalition budget. On ECL, a validation-only sweep on
NV-Tesseract and Chronos-2 selected a fixed budget of 5,128 coalitions using
same-window rank agreement and validation AOPC; this budget was then applied
unchanged to MOMENT. Validation origins, final test origins, seeds, batching
rules, and software versions are recorded in
Appendix~\ref{app:experimental_reproducibility}. These experiments assess
explanation behavior for fixed forecasters; they do not compare predictive
accuracy.

\subsection{Audit 1: Target-Specific Forecast Influence}
\label{sec:eval_faithfulness}

The first framework question asks which auxiliary channels affect a selected
forecast \(F_r(X)_h\). We therefore evaluate the channel--horizon rankings from
Section~\ref{sec:output_aware} by measuring the effect on that protected target
forecast, not by measuring latent movement.

\subsubsection{Primary protected-deletion test}

For each target \(r\), horizon \(h\), and context window, we rank the \(C-1\)
auxiliary channels and replace the top-ranked channels across the full context
with their per-window local means, always retaining the target. The number of
evaluated deletions is

$$
k=\max\!\left\{1,\left\lceil0.1\!\left(C-1\right)\right\rceil\right\}.
$$

The three 7--8-channel panels therefore primarily test identification of the
single most influential auxiliary channel; Weather (21 channels) tests the top
two; and ECL (321 channels) tests a top-32 ordering.

At up to eight equally spaced deletion checkpoints, we compute the
horizon-averaged difference \(g\) between forward AOPC (descending rank order)
and reverse AOPC (ascending rank order). The reference-normalized primary score
for each matched model--dataset--target--window unit is

$$
s
=
\frac{g - g_{\mathrm{random}}}
     {g_{\mathrm{ref}} - g_{\mathrm{random}}},
$$

where \(g_{\mathrm{random}}\) uses a random channel order and
\(g_{\mathrm{ref}}\) ranks channels by their measured singleton deletion
effects. We retain units with \(g_{\mathrm{ref}}>g_{\mathrm{random}}\), so
random ranking scores zero and the singleton reference scores one. All 1,350
units in the three-backbone five-dataset benchmark satisfy this condition.
Scores above one are valid because the singleton reference is not a
joint-deletion oracle.

We also report the secondary FPR diagnostic, which requires top-ranked deletion
to exceed absolute, random, and bottom-ranked controls. Its thresholds,
aggregation procedure, and significance tests appear in
Appendices~\ref{app:evaluation_details} and~\ref{app:fpr_results}. Neither
AOPC nor FPR is interpreted as validating latent localization or coupling.

\subsubsection{Comparison methods and runtime}

We compare forecast Jacobian and forecast Shapley against random ranking,
forecast Integrated Gradients~\citep{ig}, WinIT-style windowed
occlusion~\citep{winit}, TimeSHAP feature attribution~\citep{timeshap},
GroupSegment-SHAP~\citep{shap,groupshapley}, the direct singleton-ablation
reference, and NV-Tesseract-only attention rollout~\citep{attentionrollout}.
Runtime is explanation wall-clock time per target window, excluding forecast
calls used only to calculate the deletion metric. This comparison evaluates
ranking quality and cost for the selected target forecast, not the methods as
latent explainers. Appendix~\ref{app:comparator_details} gives all
implementation settings.

\subsubsection{Forecast robustness boundaries}

Deletion metrics depend on the replacement intervention, so headline rankings
are subject to two additional checks.

\textit{Donor replacement.} We hold the estimated rankings fixed and reevaluate
them under a training-only target-conditioned donor intervention. For each
target--window, a donor context is selected from the training split by
minimizing target-channel distance, without using attribution or forecast
outcomes. Each deleted auxiliary channel receives its trajectory from that
single donor while the target remains observed. This study covers Weather and
ECL, three target channels, ten prespecified origins, and NV-Tesseract and
Chronos-2. It tests transfer to one materially different intervention; it does
not establish intervention-invariant or causal relevance. Full construction and
aggregation details appear in Appendix~\ref{app:cross_intervention_results}.

\textit{Adjacent-window stability.} We shift a context by 10\% of its length
and compute horizon-averaged Spearman correlation and top-10\% channel overlap
between the original and shifted rankings. Stochastic methods share randomness
within each adjacent-window chain to isolate input sensitivity from Monte Carlo
variation. Stability is a separate reliability property from deletion
faithfulness: a temporally smooth ranking need not identify channels that most
affect the protected forecast, and a high-deletion ranking need not be stable
across adjacent windows. Full details are in Appendix~\ref{app:evaluation_details}.

\subsection{Audit 2: Latent Channel Localization}
\label{sec:eval_tensor_intervention}

The second framework question asks which channels localize movement in an
embedding transition. Forecast deletion cannot test this output-agnostic object.
We therefore compare raw Jacobian-flow cells with a matched finite
leave-one-channel-out intervention on the same latent transition.

For a channel coalition \(S\subseteq[C]\), let

$$
d_\tau(S)
=
\embed\!\left(X_{\tau+1}^{(S)}\right)
-
\embed\!\left(X_\tau^{(S)}\right),
$$

using identical left/right masks and zero replacement in locally standardized
coordinates. The matched finite reference for channel \(c\) is

$$
u_\tau(c)
=
\left\|
d_\tau([C])
-
d_\tau\!\left([C]\setminus\{c\}\right)
\right\|_2.
$$

We compare the Jacobian-flow score \(\phi_\tau^{\mathrm{jac}}(c)\) from
Section~\ref{sec:latent_localization} with \(u_\tau(c)\) across all
\(K\times C\) transition--channel cells. The reported statistics are Spearman
correlation across cells and top-decile enrichment: the mean finite effect
\(u_\tau(c)\) among cells ranked in the top decile by
\(\phi_\tau^{\mathrm{jac}}(c)\), relative to the mean effect over all cells.
We also report the Jacobian reconstruction residual \(r_\tau^{\mathrm{rec}}\).
The correlation and enrichment assess whether Jacobian cells order finite latent
effects; the residual assesses whether the same first-order probes reconstruct
the complete latent transition. These statistics precede temporal-kernel
aggregation and therefore test cell ordering rather than target-forecast
influence, isolated-lag attribution, or the Shapley-flow tensor.

The Shapley-flow tensor is reported as a coalition-based alternative with exact
axiomatic properties for small player sets; the arguments for its cell ordering
parallel those for Jacobian-flow, but it has no separate matched latent
evaluation in this work.

This compact study uses NV-Tesseract, ten uniformly spaced windows per dataset,
\(K=32\), and the first \(\min(C,18)\) channels. Standardization, bootstrap,
and tensor-assembly details appear in Appendix~\ref{app:evaluation_details}.

\paragraph{Tensor-assembly sensitivity.}
The scale-conditioned cumulative-depth--channel tensor is a normalized summary
of the raw localization cells. We therefore separately test how sensitive the
assembled tensor is to the choice of assembly settings. On Weather and ECL, we
compute \(K=128\) Jacobian-flow cells once per window and post-process them
under varying temporal-scale grid, number of scales \(Q\), softmax temperature
\(T_{\mathrm{sm}}\), cumulative depth \(K\), and kernel range. This is
deterministic post-processing of fixed raw cells. It tests whether the reported
channel and cumulative-depth summaries depend on assembly configuration; it is
not an additional forecast-faithfulness or cell-ordering test.
Appendix~\ref{app:latent_tensor_sensitivity} gives the full settings and
results.

\subsection{Audit 3: Latent Channel Coupling}
\label{sec:eval_coupling}

The third framework question asks whether channel pairs exhibit non-additive
latent displacement. This diagnostic requires an exposed cross-channel pathway
that can be bypassed while holding the remaining checkpoint fixed, so it is
available only for NV-Tesseract.

We evaluate the same checkpoint and windows with NV-Tesseract's cross-channel
mixing pathway enabled and bypassed. The headline statistic is the off-diagonal
Frobenius norm of the coupling matrix,

$$
\left\|G_{\mathrm{offdiag}}\right\|_F
=
\left\|G - \mathrm{diag}(G)\right\|_F.
$$

We report condition means and paired differences over 30 windows per dataset,
using the first \(\min(C,18)\) channels, the final two transitions, and a zero
baseline. Every empty, singleton, and pair coalition entering a vector-valued
Harsanyi second difference is evaluated exactly with identical left/right masks.

The paired pathway-bypass test asks whether the coupling statistic responds when
the exposed channel-mixing computation is removed. It does not identify the
responsible layer, establish data-generating causal interaction, cover the full
321-channel ECL panel, or substitute for a separately trained channel-independent
model. Mask-consistency and bootstrap procedures are specified in
Appendix~\ref{app:evaluation_details}.

\section{Results}
\label{sec:results}

We follow the claim--evidence order established in Section~\ref{sec:framework}:
target-specific forecast influence and its robustness boundaries (Audit~1),
latent channel localization and tensor sensitivity (Audit~2), and latent
coupling pathway response (Audit~3). Full dataset-level tables, confidence
intervals, secondary metrics, and implementation diagnostics appear in
Appendix~\ref{app:secondary_results}.

\subsection{Results of Audit 1: Target-Specific Forecast Influence}
\label{sec:results_faithfulness}

\subsubsection{Ranking quality and cost}
\label{sec:results_cross_backbone}

\begin{table}[t]
\centering
\caption{Common-four quality--cost comparison across all four frozen
forecasting interfaces. AOPC is the reference-normalized dataset
macro-average over ETTm1, Exchange, ILI, and Weather (higher is better);
runtime columns are geometric-mean seconds per target window (lower is
better). Every cell covers all four datasets and 120 window clusters. Bold
marks the highest non-reference AOPC within each backbone.
Appendix~\ref{app:portability_results} gives 95\% bootstrap intervals and
the complete per-method table.}
\label{tab:main_quality_cost}
\begin{tabular}{lccccccc}
\toprule
Backbone & Shapley & WinIT & Jacobian & IntGrad & GroupSHAP
         & Jac time (s) & IG time (s) \\
\midrule
\backbonea{} & \textbf{0.856} & 0.788 & 0.447 & 0.385 & 0.323 & 1.53 & 16.4 \\
Chronos-2    & 0.470 & \textbf{0.586} & 0.263 & 0.170 & 0.185 & 1.20 & 4.32 \\
MOMENT       & 0.499 & \textbf{0.818} & 0.230 & 0.172 & 0.287 & 1.05 & 18.7 \\
TimesFM      & 0.433 & \textbf{0.788} & 0.289 & 0.086 & 0.207 & 25.4 & 696.5 \\
\bottomrule
\end{tabular}
\end{table}

Table~\ref{tab:main_quality_cost} gives the cleanest cross-backbone comparison:
every method--backbone cell has identical four-dataset coverage. Two findings are
consistent across all four forecasters. First, forecast Shapley has positive skill
on every backbone but leads WinIT only on \backbonea{}; on Chronos-2, MOMENT, and
TimesFM, WinIT is the stronger method. Second, forecast Jacobian exceeds Integrated
Gradients on all four macro point estimates while being cheaper on every backbone:
$10.7\times$ faster on \backbonea{}, $3.6\times$ on Chronos-2, $17.8\times$ on
MOMENT, and $27.4\times$ on TimesFM. These findings characterize the quality--cost
tradeoff for forecast influence, not a universal ranking hierarchy.

\paragraph{321-channel stress test.}

\begin{table}[t]
\centering
\caption{ECL (321-channel) forecast-influence benchmark for the three backbones
that completed the fixed protocol. Reference-normalized AOPC skill (higher is
better) and Shapley/Jacobian wall-clock cost per target window (seconds).
TimesFM did not complete ECL and is excluded. Full five-dataset results appear
in Table~\ref{tab:forecast_faithfulness}.}
\label{tab:ecl_stress}
\begin{tabular}{lcccccc}
\toprule
Backbone & Shapley & WinIT & Jacobian & IntGrad
         & Shapley time (s) & Jacobian time (s) \\
\midrule
\backbonea{} & 0.677 & \textbf{0.908} & 0.653 & 0.779 & 451 & 27.3 \\
Chronos-2    & 0.529 & \textbf{0.758} & 0.515 & 0.478 & 1{,}110 & 8.17 \\
MOMENT       & 0.488 & \textbf{0.862} & 0.463 & 0.212 & 529 & 31.4 \\
\bottomrule
\end{tabular}
\end{table}

Table~\ref{tab:ecl_stress} shows that WinIT leads at 321 channels on all three
backbones under this deletion metric. Shapley skill ranges from 0.488 to 0.677
and Jacobian from 0.463 to 0.653; both remain well above random (zero). The
cost contrast is stark: Shapley requires 451--1{,}110 seconds per window versus
8--31 seconds for Jacobian, making Jacobian the practical default at high channel
count while Shapley remains viable as a high-budget audit.

\subsubsection{Robustness boundaries}

\textit{Donor replacement.}
Table~\ref{tab:donor_summary} reevaluates fixed local-mean rankings under a
training-only donor intervention, testing whether the ordering retains useful
signal beyond the intervention that produced it.

\begin{table}[t]
\centering
\caption{Cross-intervention robustness: macro reference-normalized AOPC under
local-mean deletion (Local) and donor replacement (Donor) on the same ten
origins, across Weather and ECL. $\Delta$ is donor minus local. All proposed-method
donor values are above random (zero). Full dataset-level intervals appear in
Table~\ref{tab:cross_intervention}.}
\label{tab:donor_summary}
\begin{tabular}{llccc}
\toprule
Backbone & Method & Local macro & Donor macro & $\Delta$ \\
\midrule
\backbonea{} & Forecast Shapley  & 0.791 & 0.468 & $-0.323$ \\
             & Forecast Jacobian & 0.652 & 0.494 & $-0.158$ \\
             & WinIT             & 0.868 & 0.535 & $-0.333$ \\
             & Integrated Gradients & 0.700 & 0.574 & $-0.126$ \\
\midrule
Chronos-2    & Forecast Shapley  & 0.541 & 0.338 & $-0.202$ \\
             & Forecast Jacobian & 0.515 & 0.469 & $-0.047$ \\
             & WinIT             & 0.672 & 0.571 & $-0.101$ \\
             & Integrated Gradients & 0.467 & 0.499 & $+0.031$ \\
\bottomrule
\end{tabular}
\end{table}

Every proposed method retains above-random ordering under donor deletion, but
every proposed-method macro point estimate decreases from its local-mean value.
Integrated Gradients and WinIT attain the highest donor macros on \backbonea{}
and Chronos-2 respectively; WinIT's donor advantage is partly attributable to
the removal of its exact intervention match under local-mean deletion. The
rankings therefore contain transferable signal but are not intervention-invariant.

\textit{Adjacent-window stability.}
Across \backbonea{} and Chronos-2, proposed forecast rankings achieve macro
Spearman correlations of 0.107--0.205 under adjacent-window shifts. Integrated
Gradients is substantially smoother (0.551--0.564) but generally less faithful
under headline AOPC. GroupSegment-SHAP reaches ECL correlation 0.822 on both
backbones despite near-zero or negative normalized faithfulness---the sharpest
illustration that temporal stability and deletion faithfulness measure different
things. Complete stability results appear in Table~\ref{tab:stability}.

\subsection{Results of Audit 2: Latent Channel Localization}
\label{sec:results_tensor_intervention}

\begin{table}[t]
\centering
\caption{Matched leave-one-channel-out intervention check for output-agnostic
Jacobian-flow localization on \backbonea{}. Cell~$\rho$ is Spearman correlation
between $\phi_\tau^{\mathrm{jac}}(c)$ and the finite reference $u_\tau(c)$
across $K\!\times\!C$ raw transition--channel cells. Top/mean is top-decile
enrichment of $u_\tau(c)$ among cells ranked in the top decile by
$\phi_\tau^{\mathrm{jac}}(c)$, relative to the mean over all cells. Mean~$r$
is the normalized Jacobian reconstruction residual. All intervals are 95\%
bootstrap. This test evaluates latent cell ordering, not forecast influence.}
\label{tab:main_latent_intervention}
\begin{tabular}{lccc}
\toprule
Dataset  & Cell $\rho$ [95\% CI]  & Top/mean [95\% CI]  & Mean $r$ \\
\midrule
ETTm1    & 0.765 [0.709, 0.815]  & 1.39 [1.29, 1.51]  & 2.902 \\
Exchange & 0.872 [0.821, 0.914]  & 1.87 [1.53, 2.26]  & 1.480 \\
ILI      & 0.511 [0.437, 0.575]  & 1.19 [1.15, 1.23]  & 1.533 \\
Weather  & 0.963 [0.954, 0.970]  & 3.17 [2.95, 3.37]  & 1.621 \\
ECL      & 0.769 [0.718, 0.817]  & 1.62 [1.48, 1.77]  & 1.759 \\
\midrule
Macro    & 0.776 [0.634, 0.905]  & 1.85 [1.36, 2.55]  & 1.859 \\
\bottomrule
\end{tabular}
\end{table}

Table~\ref{tab:main_latent_intervention} separates two conclusions that a single
faithfulness claim would conflate. The Spearman correlation is positive on every
dataset and the macro top-decile enrichment is $1.85\times$, both supporting the
claim that Jacobian-flow cells order finite latent effects. The macro reconstruction
residual of 1.859 tells a different story: the channel-wise probes, summed, are
farther from the true latent transition than the transition magnitude itself, ruling
out any interpretation of the scores as an accurate additive decomposition of the
full nonlinear transition. These two conclusions are compatible---the ranking can be
informative while the first-order linear approximation is incomplete---and both
are bounded claims about latent localization only. Neither establishes
target-forecast faithfulness nor validates the latent Shapley tensor.

\paragraph{Tensor-assembly sensitivity.}

\begin{table}[t]
\centering
\small
\caption{Sensitivity of cumulative latent-tensor assembly on 20 Weather/ECL
windows. Identical Jacobian-flow cells are post-processed under each
configuration; no additional model evaluations are performed. Channel agreement
is Spearman rank correlation against the reference setting ($K=64$, $Q=72$,
scales $[4,64]$, joint softmax, $T_{\mathrm{sm}}=1$). Depth summaries are
descriptive properties of each configuration, not faithfulness scores.}
\label{tab:latent_tensor_sensitivity}
\begin{tabular}{lcccc}
\toprule
Setting & Channel $\rho$ & Top-3 overlap
        & $\mathbb{E}[j/K]$ & Deepest-quarter mass \\
\midrule
Reference: softmax, $T_{\mathrm{sm}}=1$ & 1.000 & 1.000 & 0.687 & 0.490 \\
Unnormalized $S$                         & 0.999 & 1.000 & 0.615 & 0.352 \\
$T_{\mathrm{sm}}=0.5$                   & 0.997 & 1.000 & 0.787 & 0.672 \\
$T_{\mathrm{sm}}=2$                     & 0.999 & 1.000 & 0.594 & 0.349 \\
$K=32$                                   & 0.997 & 1.000 & 0.652 & 0.426 \\
$K=128$                                  & 0.998 & 0.983 & 0.674 & 0.463 \\
$Q=18$                                   & 1.000 & 1.000 & 0.686 & 0.490 \\
$Q=36$                                   & 1.000 & 1.000 & 0.687 & 0.490 \\
Scales $[4,32]$                          & 0.998 & 1.000 & 0.607 & 0.357 \\
Scales $[8,64]$                          & 1.000 & 1.000 & 0.699 & 0.507 \\
\bottomrule
\end{tabular}
\end{table}

Table~\ref{tab:latent_tensor_sensitivity} reveals a consistent split between the
channel and depth dimensions of the tensor. The channel marginal
$A_{\mathrm{channel}}$ is stable across all ten configurations: macro rank
agreement is at least 0.997 and top-three channel overlap is at least 0.983. The
depth profile is not invariant: deepest-quarter mass ranges from 0.349 to 0.672
as temperature and depth vary. We therefore treat channel marginals as the primary
robust summary and condition all cumulative-depth claims on the stated assembly
settings.

\begin{figure}[t]
\centering
\includegraphics[width=\linewidth]{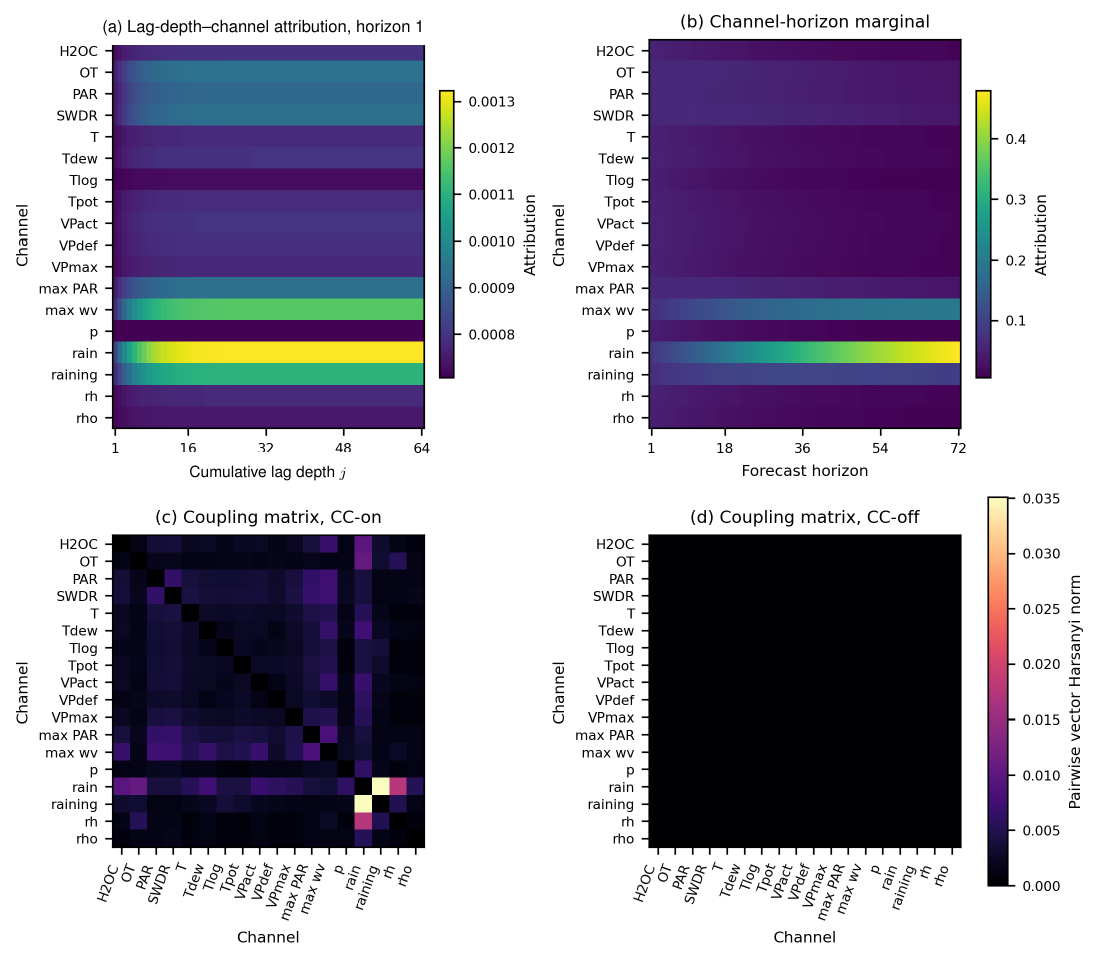}
\caption{Illustrative latent outputs on Weather with \backbonea{} at test origin
$e=52{,}695$ (the last fixed test origin, not selected by value).
Panels~(a)--(b): the scale-conditioned cumulative-depth--channel tensor at the
first temporal scale and its channel marginal $A_{\mathrm{channel}}$, showing
localization concentrated on a small channel subset that is stable across assembly
settings (Table~\ref{tab:latent_tensor_sensitivity}). Panels~(c)--(d): the
off-diagonal coupling matrix $G$ with NV-Tesseract's cross-channel pathway enabled
and bypassed under a shared color scale, showing the four-order-of-magnitude
contrast from Table~\ref{tab:main_coupling}. These are output-agnostic latent
diagnostics; they are not target-specific forecast attributions.}
\label{fig:framework_outputs_main}
\label{fig:framework_outputs}
\end{figure}

Figure~\ref{fig:framework_outputs_main} panels~(a)--(b) illustrate the
channel-concentration and depth-accumulation structure of the tensor on Weather.

\subsection{Results of Audit 3: Latent Channel Coupling}
\label{sec:results_coupling}

\begin{table}[t]
\centering
\caption{Coupling pathway-response test on \backbonea{}. CC-on/off are mean
$\pm$ standard deviation of $\|G_{\mathrm{offdiag}}\|_F$ over 30 paired
windows per dataset; $\Delta$ is the paired mean difference with a 95\%
bootstrap interval. Every bootstrap interval excludes zero. Each experiment
uses the first $\min(C,18)$ channels.}
\label{tab:main_coupling}
\begin{tabular}{lcccc}
\toprule
Dataset  & CC-on & CC-off & $\Delta$ [95\% CI] \\
\midrule
Weather  & $0.0579\pm0.0175$ & $(1.236\pm0.021)\!\times\!10^{-5}$
         & 0.0579 [0.0519, 0.0642] \\
ETTm1    & $0.0951\pm0.0128$ & $(4.124\pm0.055)\!\times\!10^{-6}$
         & 0.0951 [0.0906, 0.0995] \\
Exchange & $0.0538\pm0.0080$ & $(5.002\pm0.061)\!\times\!10^{-6}$
         & 0.0538 [0.0511, 0.0567] \\
ECL      & $0.2445\pm0.0251$ & $(1.247\pm0.007)\!\times\!10^{-5}$
         & 0.2445 [0.2358, 0.2532] \\
ILI      & $0.1138\pm0.0157$ & $(4.093\pm0.072)\!\times\!10^{-6}$
         & 0.1138 [0.1082, 0.1193] \\
\bottomrule
\end{tabular}
\end{table}

Table~\ref{tab:main_coupling} shows that coupling is approximately four orders
of magnitude larger when NV-Tesseract's cross-channel mixing pathway is enabled
than when it is bypassed on the same checkpoint and windows. All 150 paired
differences are positive and all five 95\% bootstrap intervals exclude zero,
providing strong evidence that the coupling statistic responds to the exposed
pathway. Figure~\ref{fig:framework_outputs_main} panels~(c)--(d) illustrate
this contrast on Weather: the off-diagonal entries of $G$ are substantial when
the pathway is active and collapse to a numerical floor when it is removed.

This result is bounded in four specific ways. It covers NV-Tesseract only,
because the pathway-bypass test requires an exposed and ablatable cross-channel
component not available in the other three forecasters. It uses the first
$\min(C,18)$ channels and therefore does not cover the full ECL panel. It uses
a zero baseline and two transitions, so it does not establish baseline invariance
or behavior at longer history depths. Finally, bypassing one pathway in a fixed
checkpoint is not equivalent to comparing separately trained channel-independent
models.
\section{Discussion and Conclusion}
\label{sec:discussion}

\paragraph{What the three views establish.}
The framework separates three questions that are easily conflated in
multivariate forecasting audits. For target-specific forecast influence,
output-aware Shapley provides consistently positive deletion skill across
all four forecasting interfaces, though it does not dominate every backbone;
forecast Jacobian offers a favorable quality--cost tradeoff relative to
Integrated Gradients at every scale tested. For latent localization, the
matched leave-one-channel-out intervention supports Jacobian cell ordering
($\rho=0.776$; $1.85\times$ top-decile enrichment), while the normalized
residual of 1.859 confirms that the first-order probes do not additively
reconstruct the full latent transition; tensor sensitivity further shows
that channel marginals are robust to assembly configuration whereas
cumulative-depth profiles are not. For latent coupling, the off-diagonal
Frobenius norm drops approximately four orders of magnitude when the exposed
cross-channel pathway is bypassed, confirming that the coupling statistic
responds to the architectural computation it targets. The empirical
diagnostics therefore reinforce the framework's central claim: deletion
supports forecast rankings, latent intervention supports Jacobian cell
ordering despite poor additive reconstruction, and the pathway bypass
supports coupling responsiveness -- but none of these tests transfers its
evidence to the other two objects.

\paragraph{Method choice depends on the audit regime.}
Exact Shapley supplies axiomatic attribution in small games, while
constrained sampling preserves efficiency and fixed-design linearity but
only approximates symmetry and null-player behavior. The coalition view is
useful for interaction audits but becomes prohibitively costly at 321
channels. Jacobian is the practical high-channel default; its reconstruction
residual explicitly separates localization quality from additive
completeness. WinIT is especially strong under headline AOPC because one of
its scoring windows exactly matches the full-context local-mean deletion used
by the metric; donor deletion removes this alignment and reveals
intervention sensitivity alongside transferable signal.

\paragraph{Reliability is multidimensional.}
Faithfulness, temporal stability, intervention transfer, and numerical
completeness answer distinct questions. Integrated Gradients produces
smoother adjacent-window rankings while ranking deletions less effectively;
GroupSegment-SHAP is highly stable on ECL despite near-zero or negative
normalized faithfulness. A numerically complete embedding adapter does not
validate a ranking. The framework therefore reports these diagnostics
separately rather than collapsing them into a single score, because each
measures a different aspect of what it means for an explanation to be
reliable.

\paragraph{Boundaries of the current work.}
Several limitations bound the scope of the results. The latent view
requires a forecaster that exposes an embedding interface; the coupling
bypass additionally requires an ablatable cross-channel module, which only
NV-Tesseract exposes among the forecasters tested. The matched latent
intervention covers one standardized-zero baseline, so it does not establish
baseline invariance or validate the latent Shapley tensor -- Shapley-flow
is reported as a coalition-based alternative with exact axiomatic properties
in small games, but its cell ordering has no separate matched evaluation
here. Output-aware results cover three prespecified forecast targets per
panel; on ECL this is 3 of 321 possible targets, and building a
forecast-valued lag-depth--channel--horizon tensor would require a separate
target-specific construction with one attribution computation per target.
Local-mean deletions may query out-of-distribution inputs~\citep{wang2024deletion};
the donor study tests one materially different intervention on two datasets,
not arbitrary interventions or ground-truth causal relevance. The exact
Shapley computation is exponential in the number of players, and the sampled
design enforces efficiency but only approximates symmetry and null-player
behavior; the Jacobian reconstruction residual does not calibrate the
separate local forecast score. Coupling measures model- and
baseline-conditional non-additivity in a finite channel set and can miss
higher-order interactions; it is not a Shapley interaction index and does
not imply causal interaction in the data-generating process. Portability of
the framework to MOMENT and TimesFM is conditional on the fixed orthonormal
DCT-II channel adapter; TimesFM did not complete the ECL protocol and has
no stability evaluation, so no TimesFM ECL or stability claims are made.

\paragraph{Broader impact and operational use.}
The framework may support post-hoc audits of multivariate forecasters, but
all outputs are model- and intervention-conditional associations rather than
causal explanations. In high-stakes settings -- medical monitoring,
financial risk, infrastructure management -- treating an attribution as
causal or definitive could create false confidence and consequential
errors. Appropriate mitigation is to report the stated baseline and matched
diagnostics explicitly, test conclusions under domain-relevant interventions
beyond local-mean deletion, and require independent domain validation before
any operational use. The framework's contribution is a matched set of
explanation objects and diagnostics with explicit boundaries, rather than a
single universally valid importance score.

\bibliography{tmlr}
\bibliographystyle{tmlr}

\appendix

\section{Temporal Background, Notation, and Latent Algorithm}
\label{app:background_notation_algorithm}

This appendix collects the temporal-axis background used by the
feature-axis formulation in Section~\ref{sec:framework}, a consolidated
notation table, and end-to-end pseudocode for the output-agnostic latent
path.

\subsection{Temporal-Axis Framework}
\label{app:temporal_background}

\citet{nvexplainv1} introduced a temporal semantic-flow framework for
cumulative lag-depth attribution. Given a trained forecaster with an
embedding interface $\embed:\mathbb{R}^{C\times L}\to\mathbb{R}^{D}$, we
form rolling context windows $X_\tau$ and their latent states
$Z_\tau=\embed(X_\tau)$. The temporal framework measures the scalar latent
displacement between consecutive windows,
\[
m_\tau = \|Z_{\tau+1}-Z_\tau\|_2,
\]
and treats $m_\tau$ as the semantic-flow magnitude at transition $\tau$.
For each temporal-scale index $q$, recent flow magnitudes are aggregated
with the prescribed temporal kernel $w_q$ to produce lag-depth scores:
\[
S(j,q)=\sum_{a=0}^{j-1} m_{t-1-a}\,w_q(a),
\]
where $j$ is the cumulative lag depth (the number of most-recent
historical transitions included) and $a=0$ is the most recent transition.
A softmax over lag depths gives the scale-conditioned lag-depth matrix
$A\in\mathbb{R}^{K\times Q}$, whose $q$-th column is induced by $w_q$.

The present framework retains the temporal aggregation mechanism but replaces the
scalar flow $m_\tau$ with per-channel scores $\phi_\tau(c)$. The result
is a scale-conditioned lag-depth--channel tensor whose channel sum is a
lag-depth--scale marginal. Exact equality with the scalar temporal
magnitude above is guaranteed only for univariate latent Shapley-flow
under the conditions stated in Proposition~\ref{prop:univariate_reduction}.

\subsection{Notation}
\label{app:notation}

Table~\ref{tab:notation} summarizes the main notation used throughout the
paper.

\begin{table}[t]
\centering
\caption{Main notation used throughout the paper.}
\label{tab:notation}
\begin{tabular}{ll}
\toprule
Symbol & Meaning \\
\midrule
$C$ & Number of input channels or variables \\
$L$ & Context-window length \\
$H$ & Forecast horizon length \\
$Q$ & Number of prescribed temporal scales in the latent tensor \\
$K$ & Maximum cumulative lag depth \\
$t$ & Index of the context window being explained \\
$a$ & Transition age; $a=0$ is the most recent transition before $t$ \\
$q$ & Temporal-scale index \\
$X_\tau\in\mathbb{R}^{C\times L}$ & Rolling context window at transition $\tau$ \\
$Z_\tau=\embed(X_\tau)\in\mathbb{R}^{D}$ & Latent representation of $X_\tau$ \\
$m_\tau=\|Z_{\tau+1}-Z_\tau\|_2$ & Scalar temporal semantic-flow magnitude \\
$\phi_\tau^{\mathrm{jac}}(c)$ & Jacobian-flow localization score for channel $c$ at transition $\tau$ \\
$\phi_\tau^{\mathrm{shap}}(c)$ & Shapley-flow contribution for channel $c$ at transition $\tau$ \\
$a_\tau^{\mathrm{shap}}(c)=|\phi_\tau^{\mathrm{shap}}(c)|$ & Nonnegative Shapley-flow magnitude \\
$a_\tau(c)$ & Generic nonnegative localization score ($\phi_\tau^{\mathrm{jac}}$ or $a_\tau^{\mathrm{shap}}$) \\
$s_q$ & Scale of temporal kernel $w_q$ \\
$s_{\mathrm{J}}$ & Jacobian symmetric-secant scale \\
$T_{\mathrm{sm}}$ & Softmax temperature \\
$R(j,c,q)$ & Cumulative unnormalized localization score at depth $j$, channel $c$, scale $q$ \\
$A(j,c,q)$ & Scale-conditioned normalized weight at lag depth $j$, channel $c$ \\
$G(c,c')$ & Coupling magnitude between channels $c$ and $c'$ \\
$\widehat{\Delta Z}^{(c)}_\tau$ & Jacobian-flow symmetric-probe displacement for channel $c$ \\
$r_\tau^{\mathrm{rec}}$ & Jacobian-flow additive-reconstruction residual ratio \\
$d_\tau(S)$ & Latent displacement vector for coalition $S$ at transition $\tau$ \\
$v_\tau(S)=\|d_\tau(S)\|_2$ & Scalar latent displacement magnitude for coalition $S$ \\
$u_\tau(c)$ & Finite leave-one-channel-out latent reference for channel $c$ \\
\bottomrule
\end{tabular}
\end{table}

\subsection{Output-Agnostic Latent Algorithm}
\label{app:latent_algorithm}

Algorithm~\ref{alg:feature_axis} summarizes the output-agnostic latent
path. The output-aware forecast-influence procedure uses the target-forecast
objectives in Section~\ref{sec:output_aware} and returns target-specific
channel--horizon rankings.

\begin{algorithm}[t]
\caption{Output-agnostic feature-axis semantic flow}
\label{alg:feature_axis}
\textbf{Input:} Forecaster with embedding interface $\embed$, multivariate
series $X$, context length $L$, maximum lag depth $K$, $Q$ temporal kernels
$w_q$, softmax temperature $T_{\mathrm{sm}}$, channel-flow method and
settings.\\
\textbf{Output:} Scale-conditioned latent lag-depth--channel tensor $A$,
channel--scale marginal $A_{\mathrm{channel}}$, optional coupling matrix
$G$, and the Jacobian reconstruction residual when applicable.
\begin{enumerate}
\item Form rolling context windows $X_\tau\in\mathbb{R}^{C\times L}$.
\item Compute latent states $Z_\tau=\embed(X_\tau)$.
\item For each transition $\tau$, compute per-channel flow $a_\tau(c)$
      using Jacobian-flow (Section~\ref{sec:latent_localization}) or
      Shapley-flow (Section~\ref{sec:latent_localization}).
\item Aggregate $a_\tau(c)$ over recent history with each prescribed
      temporal kernel $w_q(p)$ to obtain cumulative scores $R(j,c,q)$.
\item Apply joint softmax over depth--channel pairs to obtain $A(j,c,q)$
      and compute marginals $A_{\mathrm{channel}}$, $A_{\mathrm{depth}}$.
\item If Shapley-flow is used, compute vector-valued pairwise Harsanyi
      second differences $G_\tau(c,c')$ and average over $\mathcal{T}_t$
      to obtain the coupling matrix $G$.
\item Return $A$, $A_{\mathrm{channel}}$, optional $G$, and
      $r_\tau^{\mathrm{rec}}$ when Jacobian-flow is used.
\end{enumerate}
\end{algorithm}

\section{Estimator Details}
\label{app:algorithm_details}

\subsection{Output-Aware Forecast Jacobian Implementation}
\label{app:forecast_jacobian_details}

For a forecaster with per-window location and scale normalization,
differentiating the raw local-mean replacement path is ill-posed: away
from its constant endpoint the path is scale-invariant, while the endpoint
has zero variance. We therefore retain the exact forecast at $X$ but freeze
the location and scale measured at $X$ in the backward pass. Write
$F(U)=R(N(U);\mu(U),\sigma(U))$, where $N(U)=(U-\mu(U))/\sigma(U)$ and
the readout $R$ may use the statistics to rescale its output. The
derivative in Section~\ref{sec:output_aware} is taken through the local
chart
\[
\widetilde{F}_X(U)
=R\!\left(\frac{U-\mu(X)}{\sigma(X)};\,\mu(X),\sigma(X)\right),
\]
evaluated at $U=X$. Hence $\widetilde{F}_X(X)=F(X)$, while the
replacement direction remains non-degenerate in normalized coordinates.
Models without per-window normalization use their ordinary input
derivative.

For a black-box forecast adapter, let $d_c\in\mathbb{R}^{C\times L}$ have
row $c$ equal to $X_c-b_c$ and all other rows zero. We evaluate the local
directional quantity with the central estimate
\[
\psi^{r,\mathrm{jac}}_{c,h}
\approx
\frac{
\left|F_r(X+\epsilon d_c)_h - F_r(X-\epsilon d_c)_h\right|
}{2\epsilon},
\]
using $\epsilon=0.1$ in the benchmark. This fallback remains local and
follows the same replacement direction, but because it queries the
unmodified forecast interface it need not equal the frozen-chart derivative
when normalization statistics vary with the input.

\subsection{Baseline Choices for Shapley-Flow}
\label{app:shapley_baselines}

Shapley-flow requires a per-channel baseline for channels outside a
coalition. The implementation supports four choices:
\[
\texttt{zero},\quad
\texttt{global\_mean},\quad
\texttt{mean},\quad
\texttt{last\_value}.
\]
The first two are time-invariant. With a fixed empty-coalition mask their
empty window has zero displacement, so $v_\tau(\emptyset)=0$; these
baselines are used when exact reduction to the scalar temporal method is
required (Proposition~\ref{prop:univariate_reduction}). The latter two are
window-dependent and useful for nonstationary series, but they introduce
baseline drift, so the empty coalition may have nonzero flow. Pairwise
Harsanyi coupling always evaluates the empty, singleton, and pair
coalitions under identical left/right masks, even when the scalar Shapley
game uses a fixed empty mask for the univariate reduction.

\subsection{Exact and Sampled Shapley Computation}
\label{app:shapley_computation}

Let $P$ be the number of free players ($P=C$ for latent flow; $P=C-1$ for
target-protected forecast attribution). For $P\le8$, Shapley-flow
enumerates all $2^P$ coalitions exactly. Otherwise, the sampled design
always includes the empty and full coalitions, all singletons, and all
leave-one-out coalitions; it also includes all pairs when coupling is
requested. Additional coalition sizes are sampled with probability
proportional to $1/[k(P-k)]$, a subset is chosen uniformly at that size,
and its complement is added antithetically when budget permits. In the
regression, each retained size-$k$ row receives the total SHAP-kernel mass
for size $k$, divided by the number of retained rows at that size. A KKT
solve enforces
\[
\sum_{c=1}^{P}\phi_\tau(c)
= v_\tau([P])-v_\tau(\emptyset).
\]
Exact enumeration satisfies efficiency, symmetry, null-player, and
linearity. The sampled regression preserves the efficiency equality by
construction and is linear in the evaluated game values for a fixed design.
A realized finite design need not preserve player symmetry or assign an
exact zero to every null player.

\subsection{Jacobian Residual Bound}
\label{app:jacobian_residual_bound}

The residual $r_\tau^{\mathrm{rec}}$ defined in
Section~\ref{sec:latent_localization} compares the observed latent step
with the sum of channel-wise symmetric probes. The following result bounds
their discrepancy under a standard smoothness condition.

\begin{proposition}[Jacobian-flow residual bound]
\label{prop:jacobian_residual}
Let $f=\embed$ have a $\beta$-Lipschitz Jacobian on the relevant line
segments. Write the window step as $d=\sum_c d_c$, where channel blocks
$d_c$ have disjoint support, and let
$p_c=[f(X+s_{\mathrm{J}}d_c)-f(X-s_{\mathrm{J}}d_c)]/(2s_{\mathrm{J}})$.
Then
\[
\left\|f(X+d)-f(X)-\sum_c p_c\right\|_2
\le \frac{\beta(1+s_{\mathrm{J}})}{2}\|d\|_2^2.
\]
The reported residual ratio $r_\tau^{\mathrm{rec}}$ obeys the same bound
divided by $\|f(X+d)-f(X)\|_2+\epsilon$.
\end{proposition}
\begin{proof}
Taylor's integral remainder gives
$\|f(X+d)-f(X)-J(X)d\|_2\le\beta\|d\|_2^2/2$.
The symmetric probe satisfies
$\|p_c-J(X)d_c\|_2\le\beta s_{\mathrm{J}}\|d_c\|_2^2/2$.
Summing over channels and using disjoint support,
$\sum_c\|d_c\|_2^2=\|d\|_2^2$, gives the result.
\end{proof}

\subsection{Normalization of the Attribution Tensor}
\label{app:tensor_normalization}

The default scale-conditioned lag-depth--channel attribution applies a
joint softmax over depth--channel pairs:
\[
\sum_{j=1}^{K}\sum_{c=1}^{C}A(j,c,q)=1
\qquad\forall q.
\]
This makes each scale-conditioned slice a probability distribution over
(lag depth, channel) pairs. The implementation also supports per-channel
normalization and unnormalized scores for diagnostic use, but the main
paper reports joint normalization because it preserves direct competition
among lag-depth--channel explanations. Because $T_{\mathrm{sm}}$ is
measured in score units, the resulting concentration is conditional on both
the temperature and the scale of $R$;
Appendix~\ref{app:latent_tensor_sensitivity} quantifies this dependence.
The end-to-end latent implementation defaults to $K=128$, $T_{\mathrm{sm}}=1$,
and $s_{\mathrm{J}}=0.5$; analyses that override $K$ state their value.

\subsection{Computational Complexity}
\label{app:complexity}

For a single latent transition, Jacobian-flow requires $O(C)$ embedding
evaluations. Exact Shapley-flow requires $O(2^P)$ coalition evaluations;
sampled Shapley-flow uses the chosen coalition budget. Computing the full
coupling matrix additionally requires all $O(C^2)$ pair coalitions. In the
target-forecast benchmark, coupling is not requested and sampled Shapley
uses $O(C)$ coalitions under the linear minimum budget.

The runtime results make the crossover empirical rather than universal. At
7--21 channels, exact or small-game Shapley takes 0.15--2.35 seconds
across the three complete backbones and is often faster than Jacobian. At
321 channels, Shapley costs 451, 1{,}110, and 529 seconds per window on
NV-Tesseract, Chronos-2, and MOMENT respectively, compared with 27.3,
8.17, and 31.4 seconds for Jacobian. We therefore use exact Shapley
through eight free players, sampled Shapley for moderate audit workloads,
and Jacobian as the default when the validated coalition budget is
operationally prohibitive.

\section{Additional Experimental Details}
\label{app:experimental_details}

\subsection{Evaluation Sampling and Diagnostic Details}
\label{app:evaluation_details}

\paragraph{Test origins and aggregation.}
For a panel of length $T$, the final 20\% test segment begins at
$\lfloor0.8T\rfloor$. We round and deduplicate an equally spaced grid of
30 origins from $\max\{512,\lfloor0.8T\rfloor+1\}$ through $T$. The
context for origin $e$ is $[e-512,e)$, so an early context may begin
before the test boundary although every explained origin lies inside it.
Normalized AOPC skill is computed per target--window before averaging
targets within windows and macro-averaging dataset means; 95\% intervals
bootstrap the dataset means. Secondary paired comparisons average targets
within windows, apply two-sided Wilcoxon signed-rank tests to matched
dataset--window differences, and Holm-adjust $p$-values within each
backbone--proposed-method family. Because chronological contexts overlap,
these tests are exploratory and do not correct for within-dataset serial
dependence.

\paragraph{Cross-intervention forecast robustness.}
\label{app:cross_intervention_protocol}
We freeze rankings produced by forecast Shapley, forecast Jacobian, WinIT,
Integrated Gradients, and random, then change only the AOPC intervention.
For each target--window, candidate donor contexts are wholly contained in
the first $\lfloor0.70T\rfloor$ timestamps. We restrict candidates to the
same minute of week as the query context and choose the one minimizing
mean-squared distance between independently standardized target-channel
histories; selection uses no attribution, forecast, or post-context
outcome. Query and complete donor windows are independently standardized
per window and channel. Every deleted auxiliary channel receives its
corresponding trajectory from that one donor, preserving temporal shape
and within-donor cross-channel dependence, while the target remains
observed. The random control and singleton reference are recomputed under
donor deletion before applying the same matched-unit normalization and
top-$k$ schedule as the headline metric. We use Weather and ECL, three
target channels, and a deterministic stratified subset of ten origins from
the 30-origin grid, for 60 target--window units per backbone. Intervals
first average targets within each origin and bootstrap the ten matched
origins; two-dataset macro intervals bootstrap the two prespecified
dataset-mean differences. This check tests transfer to one materially
different intervention, not causal or intervention-invariant relevance.

\paragraph{Secondary FPR.}
For each horizon, a top-$k$ ablation passes when
\[
\frac{|\hat{y}_h-\hat{y}^{\mathrm{top}}_h|}{|\hat{y}_h|+\epsilon}\ge\alpha,
\qquad
|\hat{y}_h-\hat{y}^{\mathrm{top}}_h|
\ge\gamma|\hat{y}_h-\hat{y}^{\mathrm{random}}_h|,
\]
and, when the bottom control is used,
\[
|\hat{y}_h-\hat{y}^{\mathrm{top}}_h|
\ge\gamma|\hat{y}_h-\hat{y}^{\mathrm{bottom}}_h|.
\]
We use $\alpha=0.10$, $\gamma=1.25$, $\epsilon=10^{-12}$, and average 16
independently sampled random ablation sets per horizon. Per-dataset FPR
intervals use a 1{,}000-replicate percentile bootstrap over chronological
windows after averaging the three targets within each window; overall
intervals bootstrap dataset means. FPR is secondary because its fixed
absolute threshold can reject a correct ranking when non-target deletions
have little effect.

\paragraph{Matched latent intervention.}
The compact check uses NV-Tesseract, ten uniformly spaced windows per
dataset, $K=32$, and the first $\min(C,18)$ channels. The standardizer is
fit on the final 512-point context and applied unchanged to the preceding
$K$ observations; absent channels are zero in these standardized
coordinates. The Jacobian probe uses $s_{\mathrm{J}}=0.5$ and $Q=72$. Per-
dataset intervals bootstrap windows; the macro interval bootstraps dataset
means. As a secondary assembly check, the temporal-kernel scales from 4 to
$K$ are applied to $\phi^{\mathrm{jac}}$ and $u$ before normalization.
This comparison evaluates shared tensor assembly, not target-forecast
attribution.

\paragraph{Latent tensor sensitivity.}
The sensitivity check uses the same standardization and channel cap on ten
uniformly spaced Weather and ECL windows. It computes $K=128$ Jacobian
cells once per window, then derives every configuration in
Table~\ref{tab:latent_tensor_sensitivity} from those fixed cells. The
scale grid is linear and includes both endpoints; all reported values are
deterministic post-processing summaries.

\paragraph{Backbone adapters.}
All channels from one Chronos-2 window share a group identifier; different
batched windows receive different identifiers. Its first encoder output has
shape $C\times N\times768$; flattening the channel and token axes and
mean-pooling yields one 768-dimensional vector per window. For
NV-Tesseract, we mean-pool the post-cross-channel representation of shape
$C\times P\times1024$ over channels and apply a mask-weighted mean over
patch tokens, yielding a 1024-dimensional vector. The MOMENT and TimesFM
adapters apply the same deterministic orthonormal DCT-II across the channel
axis, run the frozen channel-independent forecaster on each transformed
series, and use the exact transpose as the inverse for forecasts. The
adapter is differentiable and has no learned, fitted, or benchmark-tuned
parameters. MOMENT (\texttt{AutonLab/MOMENT-1-large}) is loaded in
reconstruction mode: 72 masked future positions are appended and their
pretrained reconstructions are used as the forecast. TimesFM
(\texttt{google/timesfm-2.5-200m-transformers}) uses its released
point-forecast interface. No weights are fine-tuned. Latent results are
conditional on the stated pooling choices.

\paragraph{Coupling and stability.}
Coupling intervals use a 10{,}000-replicate paired-window percentile
bootstrap. All empty, singleton, and pair coalitions entering a second
difference use identical left- and right-window masks, which is necessary
for zero coupling under a channel-additive encoder when the rolling mask
changes. Stability uses up to ten adjacent-window pairs (three for ILI),
shifted by 10\% of the context length; stochastic explainers share one
seed within each chain and shared endpoints are evaluated once.
Same-window, different-seed agreement is assessed separately in the ECL
Shapley budget sweep.

\subsection{Comparator Implementations}
\label{app:comparator_details}

The direct singleton-ablation reference used to normalize the primary score
is not a competing explainer and is not an upper bound for joint top-$k$
deletion. Attention rollout is included only for NV-Tesseract. On panels
with $C\ge64$, raw-feature TimeSHAP is compute-gated: the installed
package's automatic KernelSHAP rule would use approximately
$2P+2048=2{,}690$ evaluations for $P=321$; even a 256-sample ECL
diagnostic required 215 and 155 seconds per window on NV-Tesseract and
Chronos-2 respectively. GroupSegment-SHAP, forecast Integrated Gradients,
and both proposed methods remain enabled on ECL.

Forecast Integrated Gradients keeps the target channel observed along the
integration path, uses one deterministic channel-wise mean-and-standard-
deviation-matched Gaussian reference, applies 20-node Gauss--Legendre
quadrature with gradients through the normalizer statistics, and sums
absolute input attributions over lags. The deterministic WinIT-style
adaptation replaces channel $c$ over the most recent $w$ positions by its
local mean and uses
$r^{\mathrm{WinIT}}_{c,h}=\frac{1}{3}\sum_{w\in\{32,128,512\}}
|F_r(X)_h-F_r(X^{(c,w)})_h|$. TimeSHAP is run in feature mode with 256
samples on low-channel panels; its scalar value function averages the
target forecast over horizons, so its feature ranking is shared across
horizons. GroupSegment-SHAP crosses at most six absolute-correlation
channel clusters with four equal-width temporal segments (at most 24
players) and solves horizon-specific games jointly from the same coalition
forecasts; it uses 256 sampled coalitions when exact enumeration is not
used.

Core latent Jacobian-flow uses $O(C)$ batched embedding probes. In the
headline forecast benchmark, differentiable Jacobian scoring uses one
forecast graph and one reverse-gradient computation per horizon; the
black-box fallback uses $2(C-1)$ directional forecast probes. Exact
forecast Shapley is used for at most eight non-target players. Sampled
forecast Shapley uses at least $\max\{256,4(C-1)+2\}$ coalitions; the ECL
validation sweep selects 5{,}128.

\subsection{Embedding Integrated Gradients Completeness Protocol}
\label{app:ig_completeness_protocol}

For a backbone with embedding map $\embed$ and scalar reduction $g$ (taken
as the embedding norm), Integrated Gradients~\citep{ig} from baseline
$x_0$ to input $x$ is
\[
A_i=(x_i-x_{0,i})\int_0^1
\frac{\partial\,g\!\left(\embed(x_0+a(x-x_0))\right)}{\partial x_i}\,da.
\]
For each fixed baseline, completeness gives
$\sum_i A_i=g(\embed(x))-g(\embed(x_0))$.
All four forecasters apply per-series normalization (NV-Tesseract and MOMENT
use MOMENT-derived RevIN~\citep{moment}; Chronos-2 uses per-series location
and scale~\citep{chronos2}; TimesFM uses its released
normalization~\citep{timesfm}), for which a constant baseline gives a
degenerate path. We therefore independently draw $B$ Gaussian noise
baselines using the explained window's global mean and standard
deviation--not an empirical reference distribution--and average their
attributions. The reported completeness residual is
\[
\Delta_{\mathrm{conv}}
=\frac{\left|\sum_i\bar{A}_i-\bar{\delta}\right|}
      {B^{-1}\sum_{b=1}^{B}|\delta_b|+\epsilon},
\qquad
\bar{A}=B^{-1}\textstyle\sum_b A^{(b)},\quad
\bar{\delta}=B^{-1}\textstyle\sum_b\delta_b,
\]
where $\delta_b=g(\embed(x))-g(\embed(x_0^{(b)}))$ and
$\epsilon=10^{-12}$. We report $\Delta_{\mathrm{conv}}$, the net
attribution $\sum_i\bar{A}_i$, and the absolute attribution mass
$\sum_i|\bar{A}_i|$. This tests numerical integration and adapter
differentiation; it is not a faithfulness score for either proposed ranking
method.

\subsection{Reproducibility and Compute}
\label{app:experimental_reproducibility}

All stochastic experiments use base seed~13. The target-window seed is
$13+1000t+w$ for target-channel index $t$ and zero-based window index $w$;
embedding diagnostics use $13+w$. Forecast Shapley uses 256 requested
samples subject to the linear minimum in
Appendix~\ref{app:comparator_details} and exact enumeration for at most
eight non-target players. On ECL, a validation-only sweep used target~0 at
window ends 18{,}413 and 21{,}043 with seeds 101, 211, and 307 to compare
1{,}282, 2{,}564, and 5{,}128 coalitions; 5{,}128 was retained because it
improved both same-window rank agreement and validation deletion AOPC on
both original forecasters. The final 30-origin test grid begins at 21{,}044,
so neither tuning origin enters the final evaluation. Because 512-step
contexts roll across the split boundary, the context ending at 21{,}043
overlaps the first test context; the tuning and test \emph{origins}, rather
than all context observations, are disjoint.

Forecast-query batches contain at most eight inputs. Forecast Integrated
Gradients batches at most eight interpolation nodes and 16 horizon-wise
vector--Jacobian products per graph below 64 channels; both batch sizes are
one at 64 or more channels. Multi-baseline Integrated Gradients runs once
per full multivariate window with 64 midpoint steps, eight Gaussian
baselines, and the embedding $\ell_2$ norm; its interpolation-point batch
size is $\min\{8,\max(1,\lfloor256/C\rfloor)\}$.
Figure~\ref{fig:framework_outputs} uses window seed $13+29=42$; its exactly
evaluated coupling entries are seed-independent.

The benchmark runs PyTorch~2.8.0 and Chronos forecasting package
version~2.3.1. NV-Tesseract uses the public
\texttt{run8\_best\_model\_cr.pt} checkpoint from
\texttt{nvidia/nv-tesseract-forecasting}~\citep{nvtesseractrelease}. MOMENT
and TimesFM are loaded from the identifiers
\texttt{AutonLab/MOMENT-1-large} and
\texttt{google/timesfm-2.5-200m-transformers} with no fine-tuning; both
use the parameter-free DCT-II adapter described above. The anonymized
code-and-results supplement includes the executed model definition and
adapter logic, evaluation and aggregation scripts, audited result tables,
and direct dependencies. The fitted 18-channel standardizer is not
included; the supplied loaders accept its path at runtime.

\section{Detailed and Secondary Results}
\label{app:secondary_results}

This appendix gives the complete benchmark tables, robustness results, and
secondary diagnostics for all three audit questions, followed by shared
adapter completeness results. Results are organized in the same Audit~1 /
Audit~2 / Audit~3 order as Sections~\ref{sec:evaluation_protocol}
and~\ref{sec:results}.


\subsection{Audit 1: Complete Forecast-Influence Results}
\label{app:audit1_results}

\subsubsection{Complete Five-Dataset Forecast Benchmark}
\label{app:forecast_benchmark}

Table~\ref{tab:forecast_faithfulness} gives the full five-dataset benchmark
over the three backbones that completed ECL under the fixed protocol.

\begin{table}[t]
\centering
\caption{Complete five-dataset forecast-influence benchmark. Reference-
normalized forward-minus-reverse AOPC skill: random$=0$, singleton
reference$=1$. Avg.\ is the dataset macro-average with a 95\% bootstrap
interval; Cov.\ is dataset coverage. Values above one are permitted because
the singleton reference is not a joint-deletion oracle. Bold marks the
strongest non-reference method within each backbone.}
\label{tab:forecast_faithfulness}
\begin{tabular}{lccccccc}
\toprule
Method & ETTm1 & Exch. & ILI & Weather & ECL & Avg.\ [95\% CI] & Cov. \\
\midrule
\multicolumn{8}{l}{\textit{(a) \backbonea{}}} \\
Random                  & 0.000 & 0.000 & 0.000 & 0.000 & 0.000 & 0.000 [0.000,0.000] & 5/5 \\
Channel-attn rollout    & 0.260 & 0.229 & 0.194 & 0.280 & 0.691 & 0.331 [0.221,0.516] & 5/5 \\
IntGrad-channel         & 0.281 & 0.395 & 0.277 & 0.587 & 0.779 & 0.464 [0.303,0.664] & 5/5 \\
WinIT-occlusion         & 0.785 & 0.773 & 0.742 & 0.852 & \textbf{0.908} & 0.812 [0.764,0.870] & 5/5 \\
TimeSHAP-feature        & 0.133 & 0.217 & 0.319 & 0.303 & --   & 0.243 [0.175,0.311] & 4/5 \\
GroupSegment-SHAP       & 0.322 & 0.338 & 0.375 & 0.255 & $-$0.057 & 0.247 [0.092,0.350] & 5/5 \\
Direct-ablation ref.    & 1.000 & 1.000 & 1.000 & 1.000 & 1.000 & 1.000 [1.000,1.000] & 5/5 \\
Ours--forecast Jacobian & 0.304 & 0.378 & 0.453 & 0.652 & 0.653 & 0.488 [0.363,0.613] & 5/5 \\
Ours--forecast Shapley  & \textbf{0.846} & \textbf{0.812} & \textbf{0.861} & \textbf{0.907} & 0.677 & \textbf{0.820 [0.744,0.876]} & 5/5 \\
\midrule
\multicolumn{8}{l}{\textit{(b) Chronos-2}} \\
Random                  & 0.000 & 0.000 & 0.000 & 0.000 & 0.000 & 0.000 [0.000,0.000] & 5/5 \\
IntGrad-channel         & 0.105 & 0.054 & 0.018 & 0.502 & 0.478 & 0.231 [0.050,0.413] & 5/5 \\
WinIT-occlusion         & \textbf{0.553} & \textbf{0.526} & \textbf{0.624} & 0.642 & \textbf{0.758} & \textbf{0.621 [0.555,0.690]} & 5/5 \\
TimeSHAP-feature        & 0.241 & 0.215 & 0.268 & 0.421 & --   & 0.286 [0.228,0.376] & 4/5 \\
GroupSegment-SHAP       & 0.215 & 0.157 & 0.283 & 0.085 & $-$0.017 & 0.145 [0.044,0.231] & 5/5 \\
Direct-ablation ref.    & 1.000 & 1.000 & 1.000 & 1.000 & 1.000 & 1.000 [1.000,1.000] & 5/5 \\
Ours--forecast Jacobian & 0.191 & 0.112 & 0.208 & 0.539 & 0.515 & 0.313 [0.163,0.468] & 5/5 \\
Ours--forecast Shapley  & 0.418 & 0.380 & 0.396 & \textbf{0.687} & 0.529 & 0.482 [0.395,0.597] & 5/5 \\
\midrule
\multicolumn{8}{l}{\textit{(c) MOMENT}} \\
Random                  & 0.000 & 0.000 & 0.000 & 0.000 & 0.000 & 0.000 [0.000,0.000] & 5/5 \\
IntGrad-channel         & 0.102 & 0.151 & 0.244 & 0.190 & 0.212 & 0.180 [0.134,0.220] & 5/5 \\
WinIT-occlusion         & \textbf{0.794} & \textbf{0.811} & \textbf{0.811} & \textbf{0.855} & \textbf{0.862} & \textbf{0.827 [0.804,0.850]} & 5/5 \\
TimeSHAP-feature        & 0.124 & 0.113 & 0.174 & 0.096 & --   & 0.126 [0.103,0.158] & 4/5 \\
GroupSegment-SHAP       & 0.357 & 0.289 & 0.323 & 0.178 & $-$0.035 & 0.222 [0.086,0.323] & 5/5 \\
Direct-ablation ref.    & 1.000 & 1.000 & 1.000 & 1.000 & 1.000 & 1.000 [1.000,1.000] & 5/5 \\
Ours--forecast Jacobian & 0.228 & 0.184 & 0.109 & 0.398 & 0.463 & 0.276 [0.167,0.403] & 5/5 \\
Ours--forecast Shapley  & 0.503 & 0.486 & 0.492 & 0.514 & 0.488 & 0.497 [0.488,0.505] & 5/5 \\
\bottomrule
\end{tabular}
\end{table}

On \backbonea{}, Shapley has the highest non-reference macro point estimate
(0.820 versus 0.812 for WinIT), although their exploratory paired
comparison is inconclusive (Holm-adjusted $p=0.107$). WinIT leads the
Chronos-2 and MOMENT macro-averages. Jacobian exceeds Integrated Gradients
on all three five-dataset macro point estimates, significantly so on
Chronos-2 and MOMENT but not on \backbonea{}. Because contexts overlap,
paired tests are exploratory and secondary to dataset-macro intervals.

\subsubsection{Matched Common-Four Quality and Cost}
\label{app:portability_results}

Table~\ref{tab:portability_quality_cost} gives the full common-four
comparison underlying the summary in Table~\ref{tab:main_quality_cost},
including 95\% bootstrap intervals for each AOPC entry.

\begin{table}[t]
\centering
\caption{Matched common-four interface evaluation. Reference-normalized AOPC
is the dataset macro-average over ETTm1, Exchange, ILI, and Weather with a
95\% bootstrap interval; runtime is geometric-mean seconds per target window.
Coverage is identical for every row. Higher AOPC and lower runtime are
better.}
\label{tab:portability_quality_cost}
\begin{tabular}{llccc}
\toprule
Backbone & Method & AOPC [95\% CI] & Runtime (s) & Cov. \\
\midrule
\backbonea{} & IntGrad-channel         & 0.385 [0.279,0.510] & 16.4  & 4/4; 120 \\
             & Ours--forecast Jacobian & 0.447 [0.341,0.584] & 1.53  & 4/4; 120 \\
             & GroupSegment-SHAP       & 0.323 [0.276,0.362] & 0.866 & 4/4; 120 \\
             & Ours--forecast Shapley  & 0.856 [0.824,0.891] & 0.371 & 4/4; 120 \\
             & WinIT-occlusion         & 0.788 [0.753,0.832] & 0.123 & 4/4; 120 \\
\midrule
Chronos-2    & IntGrad-channel         & 0.170 [0.036,0.390] & 4.32  & 4/4; 120 \\
             & Ours--forecast Jacobian & 0.263 [0.136,0.452] & 1.20  & 4/4; 120 \\
             & GroupSegment-SHAP       & 0.185 [0.117,0.251] & 0.623 & 4/4; 120 \\
             & Ours--forecast Shapley  & 0.470 [0.388,0.614] & 0.261 & 4/4; 120 \\
             & WinIT-occlusion         & 0.586 [0.540,0.633] & 0.0972 & 4/4; 120 \\
\midrule
MOMENT       & IntGrad-channel         & 0.172 [0.124,0.221] & 18.7  & 4/4; 120 \\
             & Ours--forecast Jacobian & 0.230 [0.139,0.344] & 1.05  & 4/4; 120 \\
             & GroupSegment-SHAP       & 0.287 [0.214,0.340] & 1.04  & 4/4; 120 \\
             & Ours--forecast Shapley  & 0.499 [0.489,0.508] & 0.447 & 4/4; 120 \\
             & WinIT-occlusion         & 0.818 [0.798,0.844] & 0.139 & 4/4; 120 \\
\midrule
TimesFM      & IntGrad-channel         & 0.086 [0.011,0.194] & 696.5 & 4/4; 120 \\
             & Ours--forecast Jacobian & 0.289 [0.151,0.430] & 25.4  & 4/4; 120 \\
             & GroupSegment-SHAP       & 0.207 [0.150,0.253] & 26.1  & 4/4; 120 \\
             & Ours--forecast Shapley  & 0.433 [0.409,0.457] & 11.0  & 4/4; 120 \\
             & WinIT-occlusion         & 0.788 [0.743,0.849] & 3.55  & 4/4; 120 \\
\bottomrule
\end{tabular}
\end{table}

\subsubsection{Cross-Intervention Forecast Robustness}
\label{app:cross_intervention_results}

Table~\ref{tab:cross_intervention} reevaluates fixed rankings under the
training-only donor intervention from
Appendix~\ref{app:cross_intervention_protocol}. All 120 model--target--window
units have valid normalization. Every donor is selected by an exact
minute-of-week match from 36--107 candidates, has its complete context
inside the training split, and leaves the target observed. Target-history
correlations range from 0.237 to 0.982; selection does not use attribution
or forecast outcomes.

\begin{table}[H]
\centering
\scriptsize
\setlength{\tabcolsep}{3.5pt}
\caption{Cross-intervention reference-normalized AOPC skill. Weather and ECL
give donor-deletion means with 95\% window-bootstrap intervals. ``Macro
local$\to$donor'' compares two-dataset means on the same ten origins;
$\Delta$ is donor minus local with a 95\% bootstrap interval. Positive skill
beats the alternative-intervention random ranking.}
\label{tab:cross_intervention}
\begin{tabular}{llcccc}
\toprule
Backbone & Method & Weather donor & ECL donor
         & Macro local$\to$donor & $\Delta$ [95\% CI] \\
\midrule
\backbonea{} & Forecast Shapley
  & 0.288 [0.200,0.385] & 0.648 [0.519,0.779]
  & 0.791$\to$0.468 & $-0.323$ [$-0.550$,$-0.095$] \\
& Forecast Jacobian
  & 0.307 [0.202,0.420] & 0.681 [0.566,0.799]
  & 0.652$\to$0.494 & $-0.158$ [$-0.309$,$-0.007$] \\
& WinIT
  & 0.282 [0.210,0.381] & 0.788 [0.651,0.928]
  & 0.868$\to$0.535 & $-0.333$ [$-0.501$,$-0.164$] \\
& Integrated Gradients
  & 0.368 [0.271,0.467] & 0.781 [0.630,0.923]
  & 0.700$\to$0.574 & $-0.126$ [$-0.148$,$-0.104$] \\
\midrule
Chronos-2 & Forecast Shapley
  & 0.186 [0.016,0.350] & 0.491 [0.366,0.621]
  & 0.541$\to$0.338 & $-0.202$ [$-0.424$,0.020] \\
& Forecast Jacobian
  & 0.328 [0.221,0.431] & 0.610 [0.506,0.708]
  & 0.515$\to$0.469 & $-0.047$ [$-0.157$,0.064] \\
& WinIT
  & 0.508 [0.403,0.602] & 0.633 [0.542,0.715]
  & 0.672$\to$0.571 & $-0.101$ [$-0.148$,$-0.054$] \\
& Integrated Gradients
  & 0.403 [0.281,0.516] & 0.595 [0.468,0.738]
  & 0.467$\to$0.499 & 0.031 [$-0.079$,0.142] \\
\bottomrule
\end{tabular}
\end{table}

Every method--dataset--backbone donor mean has an interval above zero,
confirming that locally constructed rankings retain non-random deletion
order under a distinct intervention. Two-dataset paired differences sharpen
the comparison: Shapley minus WinIT is $-0.067$ [$-0.140$,0.006] on
\backbonea{} and $-0.232$ [$-0.322$,$-0.143$] on Chronos-2; Jacobian minus
Integrated Gradients is $-0.080$ [$-0.100$,$-0.061$] and $-0.030$
[$-0.075$,0.015] respectively. Seven of eight method--backbone macro point
estimates decrease from local-mean evaluation. The donor check removes
WinIT's exact intervention match and establishes transferable signal with
intervention sensitivity, not universal ranking superiority.

\subsubsection{Adjacent-Window Explanation Stability}
\label{app:stability_results}

Table~\ref{tab:stability} reports ranking repeatability for \backbonea{}
and Chronos-2. Rank correlation and top-channel overlap measure
repeatability, not deletion faithfulness.  Integrated Gradients and attention rollout produce the smoothest rankings,
whereas both proposed forecast scores have modest adjacent-window agreement.
On ECL, forecast Shapley reaches $\rho=0.331$ on \backbonea{} and 0.166 on
Chronos-2 after the 5{,}128-coalition budget. GroupSegment-SHAP is highly
stable on ECL ($\rho=0.822$ on both forecasters) but has near-zero or
negative normalized faithfulness, confirming that stability and faithfulness
must be interpreted jointly.

\begin{table}[t]
\centering
\caption{Adjacent-window explanation stability: horizon-averaged Spearman
correlation ($\rho$) and top-10\% channel overlap with 95\% dataset-macro
bootstrap intervals. Stochastic methods share randomness within each chain.
TimeSHAP covers four datasets; other methods cover five; attention rollout
is available only for \backbonea{}.}
\label{tab:stability}
\begin{tabular}{lcc}
\toprule
Method & Spearman $\rho$ & Top-10\% overlap \\
\midrule
\multicolumn{3}{l}{\textit{(a) \backbonea{}}} \\
Channel-attn rollout    & 0.824 [0.776,0.873] & 0.677 [0.535,0.827] \\
IntGrad-channel         & 0.564 [0.477,0.657] & 0.461 [0.428,0.512] \\
WinIT-occlusion         & 0.204 [0.135,0.281] & 0.307 [0.247,0.392] \\
TimeSHAP-feature        & 0.098 [$-$0.021,0.217] & 0.257 [0.108,0.406] \\
GroupSegment-SHAP       & 0.367 [0.181,0.600] & 0.419 [0.233,0.668] \\
Direct-ablation ref.    & 0.123 [0.075,0.172] & 0.274 [0.245,0.304] \\
Ours--forecast Jacobian & 0.205 [0.149,0.271] & 0.306 [0.272,0.344] \\
Ours--forecast Shapley  & 0.179 [0.063,0.288] & 0.264 [0.196,0.332] \\
\midrule
\multicolumn{3}{l}{\textit{(b) Chronos-2}} \\
IntGrad-channel         & 0.551 [0.500,0.605] & 0.489 [0.337,0.678] \\
WinIT-occlusion         & 0.218 [0.120,0.361] & 0.303 [0.236,0.372] \\
TimeSHAP-feature        & 0.045 [$-$0.101,0.152] & 0.204 [0.058,0.321] \\
GroupSegment-SHAP       & 0.240 [0.052,0.535] & 0.374 [0.179,0.658] \\
Direct-ablation ref.    & 0.094 [0.063,0.127] & 0.241 [0.183,0.291] \\
Ours--forecast Jacobian & 0.123 [0.042,0.203] & 0.224 [0.175,0.273] \\
Ours--forecast Shapley  & 0.107 [0.034,0.183] & 0.196 [0.140,0.245] \\
\bottomrule
\end{tabular}
\end{table}

\subsubsection{Secondary FPR Diagnostics}
\label{app:fpr_results}

\begin{table}[H]
\centering
\caption{Secondary channel-ranking FPR (\%; higher is better) for three
backbones. The final columns give the dataset macro-average with a 95\%
bootstrap interval and dataset coverage. Attention rollout is available only
for \backbonea{}; TimeSHAP omits ECL; bold marks the strongest non-reference
method within each backbone.}
\label{tab:channel_faithfulness}
\begin{tabular}{lccccccc}
\toprule
Method & ETTm1 & Exch. & ILI & Weather & ECL & Avg.\ [95\% CI] & Cov. \\
\midrule
\multicolumn{8}{l}{\textit{(a) \backbonea{}}} \\
Random                  & 10.6 & 7.0  & 7.8  & 6.8  & 2.0  & 6.8 [4.2,9.1]    & 5/5 \\
Channel-attn rollout    & 19.8 & 9.4  & 6.9  & 14.8 & 23.6 & 14.9 [9.5,20.3]  & 5/5 \\
IntGrad-channel         & 20.0 & 14.3 & 13.9 & 25.6 & \textbf{24.4} & 19.6 [15.3,24.0] & 5/5 \\
WinIT-occlusion         & 36.7 & 24.4 & 27.1 & 30.2 & 24.3 & 28.5 [24.9,32.9] & 5/5 \\
TimeSHAP-feature        & 15.8 & 11.0 & 17.1 & 15.4 & --   & 14.8 [12.2,16.7] & 4/5 \\
GroupSegment-SHAP       & 20.3 & 14.8 & 16.2 & 12.6 & 2.2  & 13.2 [7.5,17.6]  & 5/5 \\
Direct-ablation ref.    & 46.2 & 32.6 & 35.1 & 30.6 & 26.1 & 34.1 [28.8,40.3] & 5/5 \\
Ours--forecast Jacobian & 20.8 & 17.4 & 18.7 & 26.4 & 19.4 & 20.5 [18.3,23.6] & 5/5 \\
Ours--forecast Shapley  & \textbf{40.8} & \textbf{28.4} & \textbf{32.2} & \textbf{33.0} & 22.3 & \textbf{31.4 [26.0,36.8]} & 5/5 \\
\midrule
\multicolumn{8}{l}{\textit{(b) Chronos-2}} \\
Random                  & 10.3 & 3.8  & 6.6  & 9.3  & 1.7  & 6.3 [3.5,9.0]    & 5/5 \\
IntGrad-channel         & 20.5 & 3.6  & 11.0 & 37.1 & 9.5  & 16.3 [7.4,26.7]  & 5/5 \\
WinIT-occlusion         & \textbf{33.5} & 15.4 & \textbf{24.6} & 37.8 & \textbf{12.4} & \textbf{24.7 [16.0,32.7]} & 5/5 \\
TimeSHAP-feature        & 23.1 & 13.9 & 16.1 & 32.1 & --   & 21.3 [15.0,28.1] & 4/5 \\
GroupSegment-SHAP       & 21.9 & 8.9  & 14.9 & 14.1 & 3.1  & 12.6 [6.8,17.8]  & 5/5 \\
Direct-ablation ref.    & 52.8 & 21.5 & 31.4 & 47.7 & 18.1 & 34.3 [22.1,45.8] & 5/5 \\
Ours--forecast Jacobian & 20.6 & 9.0  & 16.6 & 35.7 & 9.1  & 18.2 [10.6,27.3] & 5/5 \\
Ours--forecast Shapley  & 30.5 & \textbf{15.6} & 22.4 & \textbf{45.4} & 9.2 & 24.6 [14.4,35.2] & 5/5 \\
\midrule
\multicolumn{8}{l}{\textit{(c) MOMENT}} \\
Random                  & 24.9 & 25.4 & 26.9 & 24.0 & 22.9 & 24.8 [23.6,25.9] & 5/5 \\
IntGrad-channel         & 30.8 & 33.5 & 37.8 & 30.9 & 33.8 & 33.4 [31.4,35.6] & 5/5 \\
WinIT-occlusion         & \textbf{79.3} & \textbf{81.2} & \textbf{80.9} & \textbf{64.2} & \textbf{58.8} & \textbf{72.9 [64.0,80.6]} & 5/5 \\
TimeSHAP-feature        & 33.6 & 33.3 & 36.4 & 31.5 & --   & 33.7 [32.0,35.6] & 4/5 \\
GroupSegment-SHAP       & 48.8 & 44.4 & 45.6 & 37.6 & 22.5 & 39.8 [30.8,46.4] & 5/5 \\
Direct-ablation ref.    & 98.4 & 97.3 & 98.2 & 68.9 & 63.8 & 85.3 [71.5,98.1] & 5/5 \\
Ours--forecast Jacobian & 40.6 & 38.2 & 33.5 & 41.9 & 40.5 & 38.9 [35.8,41.1] & 5/5 \\
Ours--forecast Shapley  & 61.5 & 59.6 & 58.5 & 56.2 & 50.8 & 57.3 [54.0,60.2] & 5/5 \\
\bottomrule
\end{tabular}
\end{table}

FPR supports the primary AOPC conclusion. Forecast Shapley reaches 31.4\%
on \backbonea{} (versus 34.1\% for the reference and 28.5\% for WinIT) and
24.6\% on Chronos-2 (WinIT: 24.7\%). On MOMENT, Shapley reaches 57.3\% and
Jacobian 38.9\%, while WinIT remains strongest at 72.9\%.

\paragraph{AOPC normalization sensitivity.}
\label{app:faithfulness_robustness}
Table~\ref{tab:aopc_sensitivity} compares the primary mean of matched ratios
with a ratio-of-means estimand and denominator-free raw diagnostics. The
four claim-relevant pairwise orderings are unchanged across estimands.

\begin{table}[H]
\centering
\caption{AOPC normalization sensitivity for the four methods entering the
headline pairwise comparisons. Dataset macro-average point estimates.
Matched ratio: primary mean of per-unit normalized ratios. Ratio of means:
numerator and denominator aggregated before division. Raw columns are not
reference-scaled.}
\label{tab:aopc_sensitivity}
\begin{tabular}{llcccc}
\toprule
Backbone & Method & Matched ratio & Ratio of means & Raw AOPC & Raw gap \\
\midrule
\backbonea{} & WinIT-occlusion          & 0.812 & 0.845 & 0.0368 & 0.0312 \\
             & Ours--forecast Shapley  & 0.820 & 0.853 & 0.0387 & 0.0322 \\
             & IntGrad-channel         & 0.464 & 0.542 & 0.0298 & 0.0188 \\
             & Ours--forecast Jacobian & 0.488 & 0.552 & 0.0307 & 0.0197 \\
\midrule
Chronos-2    & WinIT-occlusion          & 0.621 & 0.666 & 0.0804 & 0.0446 \\
             & Ours--forecast Shapley  & 0.482 & 0.539 & 0.0802 & 0.0373 \\
             & IntGrad-channel         & 0.231 & 0.272 & 0.0654 & 0.0172 \\
             & Ours--forecast Jacobian & 0.313 & 0.369 & 0.0717 & 0.0251 \\
\bottomrule
\end{tabular}
\end{table}

\subsubsection{Explanation Runtime}
\label{app:runtime_results}

Table~\ref{tab:runtime} gives per-dataset runtimes for the three primary
backbones underlying the geometric-mean comparisons in
Table~\ref{tab:main_quality_cost}. Timing excludes forecast calls used only
to calculate the deletion metric.

\begin{table}[H]
\centering
\caption{Mean explanation runtime per target window (seconds; lower is
better). GMean is the geometric mean across available datasets. Attention
rollout is available only for \backbonea{}.}
\label{tab:runtime}
\begin{tabular}{lcccccc}
\toprule
Method & ETTm1 (7) & Exch.\ (8) & ILI (7) & Weather (21) & ECL (321) & GMean \\
\midrule
\multicolumn{7}{l}{\textit{(a) \backbonea{}}} \\
Channel-attn rollout    & 0.0149 & 0.0151 & 0.0150 & 0.0272 & 0.331  & 0.0314 \\
IntGrad-channel         & 12.1   & 13.8   & 12.1   & 35.7   & 559.7  & 33.2   \\
WinIT-occlusion         & 0.0780 & 0.0866 & 0.0781 & 0.430  & 84.5   & 0.453  \\
TimeSHAP-feature        & 29.7   & 29.7   & 29.4   & 31.5   & --     & 30.1   \\
GroupSegment-SHAP       & 0.681  & 0.730  & 0.676  & 1.67   & 22.7   & 1.66   \\
Direct-ablation ref.    & 0.0382 & 0.0407 & 0.0383 & 0.153  & 28.1   & 0.191  \\
Ours--forecast Jacobian & 1.34   & 1.34   & 1.37   & 2.21   & 27.3   & 2.72   \\
Ours--forecast Shapley  & 0.174  & 0.377  & 0.175  & 1.65   & 450.9  & 1.54   \\
\midrule
\multicolumn{7}{l}{\textit{(b) Chronos-2}} \\
IntGrad-channel         & 3.22   & 3.51   & 3.21   & 9.59   & 167.9  & 8.98   \\
WinIT-occlusion         & 0.0770 & 0.0770 & 0.0767 & 0.196  & 207.7  & 0.450  \\
TimeSHAP-feature        & 29.5   & 29.0   & 30.0   & 32.4   & --     & 30.2   \\
GroupSegment-SHAP       & 0.605  & 0.598  & 0.618  & 0.674  & 55.7   & 1.53   \\
Direct-ablation ref.    & 0.0374 & 0.0376 & 0.0369 & 0.0781 & 69.2   & 0.195  \\
Ours--forecast Jacobian & 1.13   & 1.14   & 1.18   & 1.34   & 8.17   & 1.76   \\
Ours--forecast Shapley  & 0.156  & 0.310  & 0.153  & 0.623  & 1110.5 & 1.39   \\
\midrule
\multicolumn{7}{l}{\textit{(c) MOMENT}} \\
IntGrad-channel         & 13.8   & 15.7   & 13.8   & 40.8   & 643.0  & 38.0   \\
WinIT-occlusion         & 0.0844 & 0.0976 & 0.0841 & 0.543  & 99.1   & 0.518  \\
TimeSHAP-feature        & 28.3   & 28.9   & 28.7   & 39.9   & --     & 31.1   \\
GroupSegment-SHAP       & 0.767  & 0.852  & 0.764  & 2.37   & 26.6   & 1.99   \\
Direct-ablation ref.    & 0.0387 & 0.0435 & 0.0381 & 0.196  & 33.0   & 0.211  \\
Ours--forecast Jacobian & 0.775  & 0.931  & 0.779  & 2.13   & 31.4   & 2.07   \\
Ours--forecast Shapley  & 0.197  & 0.438  & 0.197  & 2.35   & 529.4  & 1.84   \\
\bottomrule
\end{tabular}
\end{table}


\subsection{Audit 2: Detailed Latent Localization Results}
\label{app:audit2_results}

\subsubsection{Dataset-Level Matched Latent Intervention}
\label{app:latent_intervention_results}

Table~\ref{tab:latent_tensor_intervention} gives per-dataset statistics
underlying the macro summary in Table~\ref{tab:main_latent_intervention},
including the number of windows and channels used in each panel.

\begin{table}[H]
\centering
\caption{Matched leave-one-channel-out intervention check for output-agnostic
Jacobian-flow localization. Cell $\rho$ compares $\phi_\tau^{\mathrm{jac}}(c)$
with the finite reference $u_\tau(c)$ across $K\times C$ raw cells. Top/mean
is top-decile enrichment. Mean~$r$ is the Jacobian reconstruction residual.
Intervals are 95\% bootstrap. This tests latent cell ordering, not
target-forecast faithfulness.}
\label{tab:latent_tensor_intervention}
\begin{tabular}{lccccc}
\toprule
Dataset  & $N$ & $C$ & Cell $\rho$ [95\% CI] & Top/mean [95\% CI] & Mean $r$ \\
\midrule
ETTm1    & 10 & 7  & 0.765 [0.709,0.815] & 1.39 [1.29,1.51] & 2.902 \\
Exchange & 10 & 8  & 0.872 [0.821,0.914] & 1.87 [1.53,2.26] & 1.480 \\
ILI      & 10 & 7  & 0.511 [0.437,0.575] & 1.19 [1.15,1.23] & 1.533 \\
Weather  & 10 & 18 & 0.963 [0.954,0.970] & 3.17 [2.95,3.37] & 1.621 \\
ECL      & 10 & 18 & 0.769 [0.718,0.817] & 1.62 [1.48,1.77] & 1.759 \\
\midrule
Macro    & 50 & -- & 0.776 [0.634,0.905] & 1.85 [1.36,2.55] & 1.859 \\
\bottomrule
\end{tabular}
\end{table}

Applying the shared cumulative kernel to both arrays gives macro tensor
correlations of 0.923, 0.968, and 0.973 at the first, middle, and final
temporal scales, showing that deterministic tensor assembly preserves the
underlying cell ordering. The mean residual of 1.859 confirms that ranking
agreement does not imply additive vector reconstruction. This experiment
does not directly validate the latent Shapley tensor.

\subsubsection{Latent Tensor Assembly Sensitivity}
\label{app:latent_tensor_sensitivity}

Table~\ref{tab:latent_tensor_sensitivity_appendix} reports the effect of varying
assembly settings on channel rankings and depth profiles. Identical
Jacobian-flow cells from ten fixed Weather and ten fixed ECL windows are
post-processed under each configuration; no additional model evaluations
are performed.

\begin{table}[H]
\centering
\small
\caption{Sensitivity of cumulative latent-tensor assembly on 20 Weather/ECL
windows. Channel agreement is measured against the reference setting
($K=64$, $Q=72$, scales $[4,64]$, joint softmax, $T_{\mathrm{sm}}=1$).
Depth summaries are descriptive properties of each configuration, not
faithfulness scores.}
\label{tab:latent_tensor_sensitivity_appendix}
\begin{tabular}{lcccc}
\toprule
Setting & Channel $\rho$ & Top-3 overlap & $\mathbb{E}[j/K]$ & Deepest-quarter mass \\
\midrule
Reference: softmax, $T_{\mathrm{sm}}=1$ & 1.000 & 1.000 & 0.687 & 0.490 \\
Unnormalized $S$                         & 0.999 & 1.000 & 0.615 & 0.352 \\
$T_{\mathrm{sm}}=0.5$                   & 0.997 & 1.000 & 0.787 & 0.672 \\
$T_{\mathrm{sm}}=2$                     & 0.999 & 1.000 & 0.594 & 0.349 \\
$K=32$                                   & 0.997 & 1.000 & 0.652 & 0.426 \\
$K=128$                                  & 0.998 & 0.983 & 0.674 & 0.463 \\
$Q=18$                                   & 1.000 & 1.000 & 0.686 & 0.490 \\
$Q=36$                                   & 1.000 & 1.000 & 0.687 & 0.490 \\
Scales $[4,32]$                          & 0.998 & 1.000 & 0.607 & 0.357 \\
Scales $[8,64]$                          & 1.000 & 1.000 & 0.699 & 0.507 \\
\bottomrule
\end{tabular}
\end{table}

Channel rankings are insensitive to all tested assembly choices (minimum
macro rank agreement 0.997; top-three overlap 0.983--1.000). The depth
profile varies substantially: deepest-quarter mass ranges from 0.349 to
0.672 as temperature and depth change. We treat channel marginals as robust
within this compact check and condition all cumulative-depth claims on the
stated assembly settings.


\subsection{Audit 3: Coupling Pathway-Response Detail}
\label{app:coupling_results}

Table~\ref{tab:coupling_detection} gives full standard deviations and
paired bootstrap intervals for the coupling pathway-response test on
NV-Tesseract. This model-specific experiment uses the first $\min(C,18)$
channels per panel.

\begin{table}[t]
\centering
\caption{Coupling pathway-response test on \backbonea{} with cross-channel
mixing enabled (CC-on) and bypassed (CC-off). Values are mean $\pm$ standard
deviation of $\|G_{\mathrm{offdiag}}\|_F$ over 30 paired windows;
$\Delta$ is the paired mean difference with a 95\% bootstrap interval. Each
experiment uses the first $\min(C,18)$ channels.}
\label{tab:coupling_detection}
\begin{tabular}{lcccc}
\toprule
Dataset  & $N$ & CC-on & CC-off & $\Delta$ [95\% CI] \\
\midrule
Weather  & 30 & $0.0579\pm0.0175$ & $(1.236\pm0.021)\!\times\!10^{-5}$ & 0.0579 [0.0519,0.0642] \\
ETTm1    & 30 & $0.0951\pm0.0128$ & $(4.124\pm0.055)\!\times\!10^{-6}$ & 0.0951 [0.0906,0.0995] \\
Exchange & 30 & $0.0538\pm0.0080$ & $(5.002\pm0.061)\!\times\!10^{-6}$ & 0.0538 [0.0511,0.0567] \\
ECL      & 30 & $0.2445\pm0.0251$ & $(1.247\pm0.007)\!\times\!10^{-5}$ & 0.2445 [0.2358,0.2532] \\
ILI      & 30 & $0.1138\pm0.0157$ & $(4.093\pm0.072)\!\times\!10^{-6}$ & 0.1138 [0.1082,0.1193] \\
\bottomrule
\end{tabular}
\end{table}

CC-off values sit at a numerical floor consistent with floating-point
accumulation; CC-on coupling is approximately four orders of magnitude
larger. All 150 paired differences are positive. Under the mask-consistent
vector-Harsanyi definition, this shows that the coupling statistic responds
to the exposed cross-channel pathway. It does not establish causal
interaction in the data or the behavior of a separately trained
channel-independent model.


\subsection{Embedding-Adapter Completeness}
\label{app:ig_results}

Table~\ref{tab:ig_completeness} reports multi-baseline Integrated Gradients
completeness residuals for all four forecasting interfaces. Low
$\Delta_{\mathrm{conv}}$ supports the numerical consistency of each
embedding path. These values do not measure ranking, stability, or
latent-tensor quality.

\begin{table}[H]
\centering
\caption{Multi-baseline Integrated Gradients completeness check over the
embedding. Lower $\Delta_{\mathrm{conv}}$ is better. This is not a
ranking-quality test.}
\label{tab:ig_completeness}
\begin{tabular}{lccc}
\toprule
Backbone & $\Delta_{\mathrm{conv}}$ (mean) & Embedding effect & Embedding dim \\
\midrule
\backbonea{} & 0.0050 & 1.301  & 1024 \\
Chronos-2    & 0.0112 & 15.909 & 768  \\
MOMENT       & 0.0001 & 2.214  & 1024 \\
TimesFM      & 0.0059 & 0.915  & 1280 \\
\bottomrule
\end{tabular}
\end{table}

\paragraph{Integration-step sensitivity.}
\label{app:ig_step_sensitivity}
On NV-Tesseract and Chronos-2, we recomputed 128 and 256 steps for every
window with a 64-step residual above 5\%. This covered nine Weather windows
per backbone and two additional Chronos-2 Exchange windows. Exchange
residuals decreased but Weather residuals did not
(Table~\ref{tab:ig_step_sensitivity}), so we retain the globally specified
64-step rule.

\begin{table}[H]
\centering
\caption{Completeness residual on windows with $\Delta_{\mathrm{conv}}>0.05$
at 64 steps. Lower is better.}
\label{tab:ig_step_sensitivity}
\begin{tabular}{llrccc}
\toprule
Backbone  & Dataset  & $n$ & 64 steps & 128 steps & 256 steps \\
\midrule
\backbonea{} & Weather  & 9 & 0.0790 & 0.0793 & 0.0800 \\
Chronos-2    & Weather  & 9 & 0.1156 & 0.1221 & 0.1196 \\
Chronos-2    & Exchange & 2 & 0.0538 & 0.0147 & 0.0029 \\
\bottomrule
\end{tabular}
\end{table}

\section{Additional Properties and Proofs}
\label{app:basic_properties}

This appendix proves the three formal properties cited in the main text.
Propositions~\ref{prop:univariate_reduction} and~\ref{prop:shapley_efficiency}
concern the latent Shapley-flow game; Proposition~\ref{prop:zero_coupling}
concerns the coupling matrix. We use the notation of
Section~\ref{sec:framework} and Appendix~\ref{app:notation} throughout.

\begin{proposition}[Reduction to temporal semantic flow]
\label{prop:univariate_reduction}
If $C=1$, with a time-invariant per-channel baseline and identical left/right
masks at both transition endpoints, then Shapley-flow satisfies
$\phi_\tau^{\mathrm{shap}}(1)=m_\tau$. Consequently, aggregating with any
temporal kernel $w_q$ and applying the joint depth--channel softmax followed
by single-channel marginalization exactly recovers the scale-conditioned
lag-depth summary of \citet{nvexplainv1}.
\end{proposition}

\begin{proof}
\textbf{Part 1: $\phi_\tau^{\mathrm{shap}}(1)=m_\tau$.}

With $C=1$ there is a single player, so $[C]=\{1\}$ and the only
coalition subsets are $\emptyset$ and $\{1\}$.

\emph{Game values.}
By definition, $v_\tau(S)=\|d_\tau(S)\|_2$ where
\[
d_\tau(S)=\embed\!\left(X_{\tau+1}^{(S)}\right)-\embed\!\left(X_\tau^{(S)}\right).
\]
For $S=\{1\}$, both endpoints use the observed channel, so
$X_{\tau+1}^{(\{1\})}=X_{\tau+1}$ and $X_\tau^{(\{1\})}=X_\tau$, giving
\[
v_\tau(\{1\})=\|Z_{\tau+1}-Z_\tau\|_2=m_\tau.
\]
For $S=\emptyset$, channel 1 is replaced by the time-invariant baseline
$\bar{X}_{\tau,1}$ at both endpoints. Since the baseline does not change
between $\tau$ and $\tau+1$, both coalition inputs are identical:
$X_{\tau+1}^{(\emptyset)}=X_\tau^{(\emptyset)}$. Therefore
$d_\tau(\emptyset)=\mathbf{0}$ and
\[
v_\tau(\emptyset)=\|\mathbf{0}\|_2=0.
\]

\emph{Shapley value with one player.}
The Shapley-flow formula with $C=1$ and $c=1$ has a single term:
\[
\phi_\tau^{\mathrm{shap}}(1)
=\sum_{S\subseteq\{1\}\setminus\{1\}}
\frac{|S|!\,(1-|S|-1)!}{1!}
\bigl[v_\tau(S\cup\{1\})-v_\tau(S)\bigr].
\]
The only term in the sum has $S=\emptyset$, $|S|=0$:
\[
\phi_\tau^{\mathrm{shap}}(1)
=\frac{0!\cdot 0!}{1!}\bigl[v_\tau(\{1\})-v_\tau(\emptyset)\bigr]
=1\cdot(m_\tau-0)=m_\tau.
\]
Since $\phi_\tau^{\mathrm{shap}}(1)=m_\tau\ge0$, the nonnegative magnitude
is $a_\tau^{\mathrm{shap}}(1)=|\phi_\tau^{\mathrm{shap}}(1)|=m_\tau$.

\textbf{Part 2: Tensor reduction.}

With $C=1$ the cumulative unnormalized score at depth $j$ and scale $q$ is
\[
R(j,1,q)=\sum_{p=0}^{j-1}a_{t-1-p}(1)\,w_q(p)
=\sum_{p=0}^{j-1}m_{t-1-p}\,w_q(p)=S(j,q),
\]
where $S(j,q)$ is the temporal semantic-flow lag-depth score defined in
Appendix~\ref{app:temporal_background}. Applying the joint softmax over
depth--channel pairs with $C=1$ gives
\[
A(j,1,q)=
\frac{\exp(R(j,1,q)/T_{\mathrm{sm}})}
     {\displaystyle\sum_{j'=1}^{K}\sum_{c'=1}^{1}\exp(R(j',c',q)/T_{\mathrm{sm}})}
=\frac{\exp(S(j,q)/T_{\mathrm{sm}})}
     {\displaystyle\sum_{j'=1}^{K}\exp(S(j',q)/T_{\mathrm{sm}})},
\]
which is precisely the scale-conditioned temporal softmax of
\citet{nvexplainv1}. Finally, channel marginalization with $C=1$ is trivial:
\[
A_{\mathrm{channel}}(1,q)=\sum_{j=1}^{K}A(j,1,q)=1,
\]
so no information is lost. The depth marginal $A_{\mathrm{depth}}(j,q)=A(j,1,q)$
is identically the temporal lag-depth distribution of \citet{nvexplainv1}.
\end{proof}

\begin{proposition}[Shapley efficiency for the channel-flow game]
\label{prop:shapley_efficiency}
For any transition game $v_\tau\colon 2^{[C]}\to\mathbb{R}$, exact
Shapley-flow satisfies
\[
\sum_{c=1}^{C}\phi_\tau^{\mathrm{shap}}(c)
=v_\tau([C])-v_\tau(\emptyset).
\]
The constrained sampled estimator described in
Appendix~\ref{app:shapley_computation} enforces the same equality for its
fitted coefficients.
\end{proposition}

\begin{proof}
\textbf{Exact enumeration.}

Define the shifted game $w_\tau(S)=v_\tau(S)-v_\tau(\emptyset)$, so that
$w_\tau(\emptyset)=0$. The Shapley value is equivariant under constant
shifts of the game: for every coalition $S\subsetneq[C]$ and player $c\notin S$,
the marginal contribution $[v_\tau(S\cup\{c\})-v_\tau(S)]=[w_\tau(S\cup\{c\})-w_\tau(S)]$
is unchanged. Hence $\phi_\tau^{\mathrm{shap}}(c)$ computed from $v_\tau$
equals the Shapley value of player $c$ in $w_\tau$.

We show $\sum_c\phi_{w_\tau}(c)=w_\tau([C])$. Summing the Shapley formula over
all $c\in[C]$:
\[
\sum_{c=1}^{C}\phi_{w_\tau}(c)
=\sum_{c=1}^{C}
\sum_{S\subseteq[C]\setminus\{c\}}
\frac{|S|!\,(C-|S|-1)!}{C!}
\bigl[w_\tau(S\cup\{c\})-w_\tau(S)\bigr].
\]
Reindex by ordered pairs $(S,T)$ with $S\subsetneq T\subseteq[C]$ and
$|T\setminus S|=1$, i.e.\ $T=S\cup\{c\}$ for the unique $c=T\setminus S$.
Each such pair contributes weight $|S|!(C-|T|)!/C!$ to the sum. Collecting
by coalition $T$, each $T\ne\emptyset$ appears:
\begin{itemize}
\item with coefficient $+1$ for each $c\in T$ (i.e.\ $|T|$ times), each
      time with weight $(|T|-1)!(C-|T|)!/C!$, contributing
      $+v_\tau(T)\cdot|T|\cdot(|T|-1)!(C-|T|)!/C!=+v_\tau(T)\cdot|T|!(C-|T|)!/C!$.
\item with coefficient $-1$ for each $c\notin T$ (i.e.\ $C-|T|$ times),
      each time with weight $|T|!(C-|T|-1)!/C!$, contributing
      $-v_\tau(T)\cdot(C-|T|)\cdot|T|!(C-|T|-1)!/C!=-v_\tau(T)\cdot|T|!(C-|T|)!/C!$.
\end{itemize}
These contributions cancel for every $T$ with $\emptyset\subsetneq T\subsetneq[C]$.
For $T=[C]$, the negative contribution is absent ($C-C=0$ terms), leaving
$+w_\tau([C])\cdot C!\cdot 0!/C!=+w_\tau([C])$.
For $T=\emptyset$, both contributions are absent. Therefore
$\sum_c\phi_{w_\tau}(c)=w_\tau([C])=v_\tau([C])-v_\tau(\emptyset)$.

\textbf{Constrained sampled estimator.}

The sampled estimator fits coefficients $\hat\phi\in\mathbb{R}^C$ by
weighted least squares on the evaluated game values, subject to the equality
constraint $\mathbf{1}^\top\hat\phi=v_\tau([C])-v_\tau(\emptyset)$. The KKT
optimality conditions include this constraint as a primal feasibility
requirement, so any solution to the KKT system satisfies
$\sum_c\hat\phi_c=v_\tau([C])-v_\tau(\emptyset)$ by construction.
\end{proof}

\begin{proposition}[Zero coupling for channel-additive encoders]
\label{prop:zero_coupling}
Suppose $\embed(X)=a+\sum_{c=1}^{C}f_c(X_c)$ for some function $a$ and
per-channel maps $f_c$. If the per-channel baseline $\bar{X}_{\tau,c}$ used
at both the left ($\tau$) and right ($\tau+1$) endpoints of the transition
is the same vector for each channel $c$ (i.e.\ the baseline is channelwise
and time-invariant within each transition evaluation), then for every pair of
distinct channels $c,c'\in[C]$ and every transition $\tau$,
\[
G_\tau(c,c')=
\bigl\|d_\tau(\{c,c'\})-d_\tau(\{c\})-d_\tau(\{c'\})+d_\tau(\emptyset)\bigr\|_2=0.
\]
\end{proposition}

\begin{proof}
\textbf{Step 1: Linearity of $d_\tau(S)$ in active channels.}

Under channel-additivity, for any coalition $S\subseteq[C]$:
\begin{align*}
\embed\!\left(X_t^{(S)}\right)
&= a+\sum_{c\in S}f_c\!\left((X_t)_c\right)
   +\sum_{c\notin S}f_c\!\left(\bar{X}_{\tau,c}\right),
   \qquad t\in\{\tau,\tau+1\}.
\end{align*}
The baseline term $f_c(\bar{X}_{\tau,c})$ is the same at both endpoints by
assumption. Therefore:
\begin{align*}
d_\tau(S)
&=\embed\!\left(X_{\tau+1}^{(S)}\right)-\embed\!\left(X_\tau^{(S)}\right)\\
&=\sum_{c\in S}\Bigl[f_c\!\left((X_{\tau+1})_c\right)-f_c\!\left((X_\tau)_c\right)\Bigr]
  +\sum_{c\notin S}\Bigl[f_c(\bar{X}_{\tau,c})-f_c(\bar{X}_{\tau,c})\Bigr]\\
&=\sum_{c\in S}\delta_{\tau,c},
\end{align*}
where $\delta_{\tau,c}=f_c((X_{\tau+1})_c)-f_c((X_\tau)_c)\in\mathbb{R}^D$
depends only on channel $c$ and the transition, not on the coalition $S$.

In particular $d_\tau(\emptyset)=\mathbf{0}$, so we can write
$d_\tau(S)=d_\tau(\emptyset)+\sum_{c\in S}\delta_{\tau,c}$ for any $S$.

\textbf{Step 2: The vector second difference vanishes.}

Expanding each term using Step~1:
\begin{align*}
d_\tau(\{c,c'\}) &= \delta_{\tau,c}+\delta_{\tau,c'},\\
d_\tau(\{c\})    &= \delta_{\tau,c},\\
d_\tau(\{c'\})   &= \delta_{\tau,c'},\\
d_\tau(\emptyset)&= \mathbf{0}.
\end{align*}
Substituting:
\begin{align*}
&d_\tau(\{c,c'\})-d_\tau(\{c\})-d_\tau(\{c'\})+d_\tau(\emptyset)\\
&\quad=(\delta_{\tau,c}+\delta_{\tau,c'})-\delta_{\tau,c}-\delta_{\tau,c'}+\mathbf{0}
=\mathbf{0}.
\end{align*}
Hence $G_\tau(c,c')=\|\mathbf{0}\|_2=0$.

\textbf{Step 3: Contrast with scalar-norm second differences.}

The zero result relies critically on computing the second difference
\emph{before} applying the norm. For comparison, suppose instead one
defined a scalar game $v_\tau(S)=\|d_\tau(S)\|_2$ and computed the
second difference of game values:
\[
\|d_\tau(\{c,c'\})\|_2-\|d_\tau(\{c\})\|_2-\|d_\tau(\{c'\})\|_2
+\|d_\tau(\emptyset)\|_2.
\]
Under channel-additivity this equals
\[
\|\delta_{\tau,c}+\delta_{\tau,c'}\|_2
-\|\delta_{\tau,c}\|_2
-\|\delta_{\tau,c'}\|_2
+0,
\]
which in general is \emph{nonzero} because the triangle inequality is strict
whenever $\delta_{\tau,c}$ and $\delta_{\tau,c'}$ are non-collinear.
Specifically, $\|\delta_{\tau,c}+\delta_{\tau,c'}\|_2
<\|\delta_{\tau,c}\|_2+\|\delta_{\tau,c'}\|_2$ unless the vectors are
parallel, so the scalar-norm second difference is strictly negative for
non-collinear channel effects. This scalar-norm second difference therefore
detects apparent interaction even for a strictly channel-additive encoder,
purely as an artefact of the geometry of the $\ell_2$ norm. Operating on
displacement vectors before taking the norm, as in the definition of
$G_\tau(c,c')$, avoids this artefact by construction.

\textbf{Step 4: Generalization to $G(c,c')$.}

Since $G_\tau(c,c')=0$ for every $\tau\in\mathcal{T}_t$, the
time-averaged coupling
$G(c,c')=|\mathcal{T}_t|^{-1}\sum_\tau G_\tau(c,c')=0$ as well.
\end{proof}
\end{document}